\documentclass[letterpaper]{article}

\usepackage[T1]{fontenc}

\usepackage{geometry}
\usepackage{setspace}

\usepackage[articletitle = true]{achemso}

\usepackage{graphicx}
\usepackage{pdfpages}
\usepackage{float}
\newfloat{scheme}{htbp}{los}
\floatname{scheme}{Scheme}
\floatname{chart}{Chart}
\newfloat{graph}{htbp}{loh}

\usepackage{chemformula}
\usepackage[version = 4]{mhchem}

\usepackage{amsmath}
\usepackage{booktabs}
\newcommand*{\ul}[1]{\underline{#1}}

\usepackage{authblk}
\author[1]{Luca Mondonico}
\author[2]{Jacob Florian}
\author[1]{Ryan Lam}
\author[1,3,4]{Yi Cui}
\author[2]{Zhenan Bao*}
\affil[1]{Department of Materials Science and Engineering, Stanford University, Stanford, California 94305, United States}
\affil[2]{Department of Chemical Engineering, Stanford University, Stanford, California 94305, United States}
\affil[3]{Department of Energy Science and Engineering, Stanford University, Stanford, California 94305, United States}
\affil[4]{Stanford Institute for Materials and Energy Sciences, SLAC National Accelerator Laboratory, Menlo Park, California 94025, United States}

\title{Predicting Multicomponent Mixture Properties with Hierarchical Representation Learning}
\date{*Email: zbao@stanford.edu}

\begin{document}

\maketitle

\begin{abstract}
The properties of multicomponent mixtures, from battery electrolytes to ionic liquids and deep eutectic solvents, depend on the molecular structure of each component, the composition and the interactions among components. Machine-learning models for such mixtures often assign fixed solvent and salt roles or accept only a single salt, which limits the formulations they can represent. Here we introduce PerForm, a hierarchical model that represents a mixture from chemical moieties to molecules to the full formulation and treats all components interchangeably, so that one architecture handles variable numbers of solvents and salts, including salt-free mixtures, with predictions invariant to component order. On public benchmarks of ionic conductivity, viscosity, density and enthalpy of mixing, PerForm achieves state-of-the-art performance on four of the five tasks against seven baselines, reducing root-mean-square error by up to 26\% relative to the strongest baseline, without pretraining or three-dimensional structures. Ablations attribute this performance to both the moiety-level molecular encoder and attention across components, and the model generalizes to unseen compositions. We further validate PerForm experimentally by measuring the conductivity of published electrolyte formulations excluded from its training data.
\end{abstract}

\section*{Keywords}

mixture property prediction; multicomponent mixtures; molecular representation learning; hierarchical attention; formulation design

\section{Introduction}\label{introduction-1}
\label{sec:introduction}

Data-driven approaches are increasingly used in electrolyte design\cite{Kim2023data} and molecular discovery\cite{Stokes2020}, but predicting the properties of multicomponent mixtures requires representations that account for both chemical structure and composition. Because chemical moieties form molecules that combine into formulations with generally non-additive properties\cite{zhang2024learning,chew2025mixtures}, representations built around this hierarchy can connect local chemistry to interactions between components.

Ionic conductivity (IC) prediction for battery electrolytes provides a motivating example of this problem. Li-metal anodes have a theoretical specific capacity of 3,860\,mAh/g, compared with 372\,mAh/g for graphite\cite{Lin2017,Cheng2017}, but their performance depends strongly on electrolyte chemistry\cite{Tikekar2016,Zhang2024,Bard2022}. Although modern Li-metal electrolytes combine multiple solvents, salts, and additives\cite{Chang2022,Efaw2023,Kim2023hee}, conductivity benchmarks and published evaluations of models such as F-GCN and SMI-TED-IC have concentrated on single-salt Li-ion formulations\cite{Sharma2023,zohair2025smi,de2024calisol}, leaving evaluation across multi-salt mixtures limited.

Electrolyte modeling spans descriptor-based methods, density functional theory\cite{duignan2021toward}, machine-learning force fields\cite{gong2025predictive,magduau2023machine}, and molecular representation learning. Within representation learning, SMILES-based approaches learn molecular embeddings and combine them into mixture representations\cite{Soares2023,priyadarsini2024improving,li2024coeff}, whereas topology-based models such as MolSets aggregate molecular graph representations\cite{zhang2024learning}. Geometry-based methods, including DiffMix and Uni-ELF, add explicit 3D information at the cost of conformer generation or simulation\cite{zhu2024differentiable,zeng2024uni}. These methods also differ in their use of pretraining: F-GCN\cite{Sharma2023} draws on widely used graph neural network encoders\cite{scarselli2009graph,kipf2017semi,velickovic2018graph,gilmer2017neural} pretrained on quantum-chemical properties, whereas SMI-TED-IC\cite{zohair2025smi} fine-tunes a transformer pretrained on molecular strings. Whether additional geometric information improves prediction depends on the task and dataset\cite{cordero2024dimension}.

In our previous work, we developed HELENA, which uses hierarchical moiety representations to predict Coulombic efficiency in lithium-metal electrolytes\cite{su2026helena}. PerForm generalizes this approach to multicomponent mixture-property learning through a shared formulation representation without fixed solvent or salt roles. Whereas HELENA used separate solvent and salt attention to predict a single property, PerForm uses one formulation encoder for variable numbers of solvents and salts and is evaluated on four property types. Its molecular encoder, MOTIF (Moiety Topological Interaction Framework), combines hard adjacency masking with multiplicative topological-distance weighting, connecting local moiety connectivity to longer-range relationships within the molecular graph. The molecular representations then pass through this shared formulation encoder, which, together with masked pooling, guarantees invariance to component ordering. Learned multiplicative gates incorporate molar ratios and temperature into this hierarchical representation.

To evaluate this generalization, we benchmark PerForm on public datasets for electrolyte conductivity, ionic-liquid and deep-eutectic-solvent viscosity, and liquid-mixture density and enthalpy of mixing, spanning chemically distinct systems that range from mixtures with several salts to those containing no salt. The same architecture is trained separately for each task and compared with seven baseline models wherever their input representations support the dataset, with common subsets providing additional comparisons on identical formulations supported by all eight models. We further test generalization to compositions absent from training and use architectural ablations on CALiSol\cite{de2024calisol} to distinguish the contribution of each mechanism from that of its input information. Finally, because benchmark test sets come from the same datasets as the training data, we also evaluate the trained CALiSol models on twelve published electrolytes, absent from training, that we prepared and measured in-house.

\section{Results and Discussion}\label{results}
\label{sec:results}

\subsection{PerForm and MOTIF architecture}\label{perform-and-motif-architecture}
\label{ssec:model_architecture}

\begin{figure}[tbp]
\centering
\includegraphics[width=0.9\linewidth]{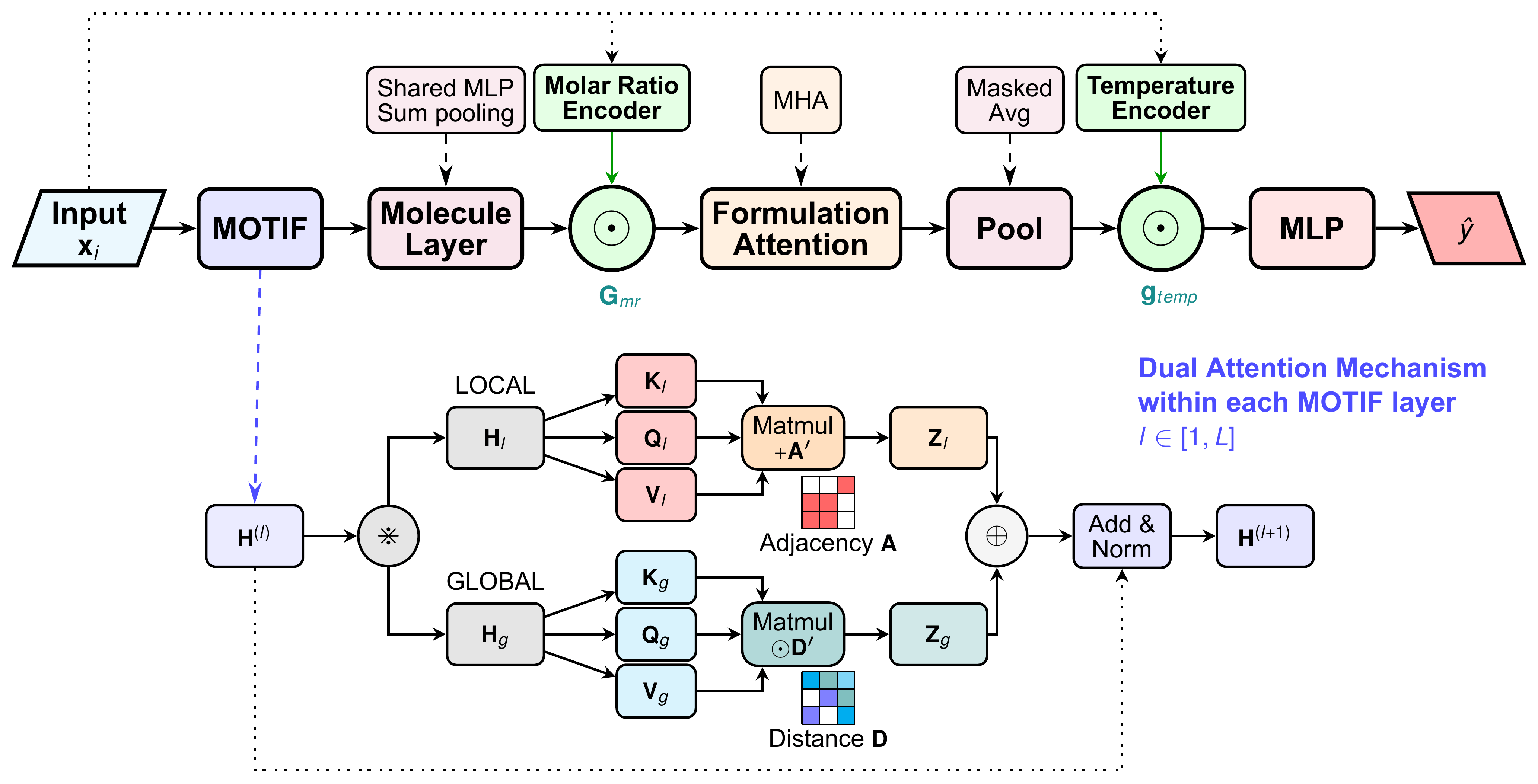}
\caption{\textbf{Hierarchical architecture of PerForm and the MOTIF molecular encoder.} The top panel shows the full pipeline: MOTIF encoding, a shared molecular transformation MLP, component-amount gating (\(\mathbf{G}_{mr}\)), role-agnostic formulation multi-head attention (MHA), masked pooling, temperature gating (\(\mathbf{g}_{temp}\)), and a multilayer perceptron (MLP) prediction head. The molecule layer uses a shared two-layer MLP with residual addition and layer normalization, followed by masked sum pooling over moieties. The molar-ratio encoder shown in the diagram processes the supplied component amounts, whose conventions are specified in Section~\ref{sec:data_methods}. The bottom panel shows the local adjacency-masked and global distance-weighted branches of MOTIF. Their outputs are concatenated and combined with the input through a residual connection (Eq.~\ref{eq:6}). The symbols \(\oplus\) and \(\odot\) denote concatenation along the feature dimension and element-wise multiplication, respectively.}
\label{fig:model_architecture}
\end{figure}

PerForm represents a mixture through the hierarchy of chemical moieties, molecules and formulations, using component SMILES strings, amounts and temperature to predict a mixture property (\textbf{Figure~\ref{fig:model_architecture}}; \textbf{Sup\-ple\-men\-ta\-ry Section \ref{app:appx_model}}). This construction allows the molecular encoder to describe local chemical structure before the formulation encoder learns how the component representations combine within a mixture.

At the molecular level, MOTIF uses two attention branches with complementary structural constraints. The local branch lets each moiety attend to itself and its directly bonded neighbors through a hard adjacency mask, whereas the global branch multiplicatively weights learned, nonnegative attention scores by topological distance. Their combination represents both local connectivity and relationships along longer paths through the molecular graph without requiring three-dimensional conformations (Section~\ref{motif-molecular-encoder}).

The formulation encoder then combines these molecular representations with their component amounts and applies shared attention across the components, allowing multiple solvents and salts to occupy interchangeable positions. Masked pooling makes the output invariant to component ordering, after which a learned temperature gate conditions the representation for property regression (Section~\ref{ssec:formulation_encoder}). The full model contains approximately 6.37 million trainable parameters, whose allocation across model components is detailed in \textbf{Sup\-ple\-men\-ta\-ry Section \ref{app:model_complexity}} and \textbf{Sup\-ple\-men\-ta\-ry Table \ref{tab:parameter_breakdown}}.

\subsection{Public benchmarks across mixture properties}\label{public-mixture-benchmarks}

The five full benchmarks cover four property types and different formulation structures. CALiSol-23\cite{de2024calisol}, denoted CALiSol hereafter, provides 10,280 electrolyte-conductivity records with one salt and up to four solvents after preprocessing and the exclusions described in Section~\ref{ssec:unseen_validation}. ILThermo\cite{dong2007ilthermo,kazakov2013ilthermo}, obtained through CheMixHub\cite{rajaonson2025chemixhub}, contributes 69,983 viscosity records spanning pure components and mixtures with up to three salts. The DES viscosity benchmark contains 3,325 records of binary formulations, including both salt-containing and neutral pairs\cite{makarov2025viscosity}. The two CheW benchmarks use the same 29,633 salt-free compositions with one to five components at 300 K, with density and enthalpy of mixing obtained from molecular simulations\cite{chew2025mixtures}. Dataset sources, retained chemical coverage and preprocessing are documented in \textbf{Sup\-ple\-men\-ta\-ry Section \ref{app:dataset_construction}} and \textbf{Sup\-ple\-men\-ta\-ry Tables \ref{tab:datasets} and \ref{tab:dataset_splits}}.

Because some baseline implementations require a single salt, a neutral solvent or a restricted set of elements, we report full-dataset results only for models that can represent every row and also evaluate ILThermo-common (44,966 rows) and DES-common (2,358 rows), which all eight models can represent. The compatibility rules and input adaptations that define these comparisons are specified in \textbf{Sup\-ple\-men\-ta\-ry Sections \ref{app:compatibility} and \ref{app:baseline_adaptations}} and \textbf{Sup\-ple\-men\-ta\-ry Table \ref{tab:compatibility}}.

\subsection{Property prediction and compositional generalization}\label{property-prediction-and-compositional-generalization}
\label{ssec:log_vs_nonlog}

We first examined the choice of conductivity target on CALiSol by training PerForm on either log-transformed ionic conductivity (LIC) or conductivity in mS/cm (IC), using the five-fold cross-validation procedure described in Section~\ref{validation-and-generalization-protocols}. The LIC model gives a test root-mean-square error (RMSE) of 0.089 \(\pm\) 0.005 and R\textsuperscript{2} = 0.984 \(\pm\) 0.002, whereas the IC model gives RMSE 0.609 \(\pm\) 0.092 mS/cm and R\textsuperscript{2} = 0.980 \(\pm\) 0.006 (\textbf{Table~\ref{tab:log_vs_ic}}). The more uniform residuals on the log scale motivate LIC for the conductivity benchmark, consistent with the variance-stabilizing rationale for logarithmic transformations\cite{osborne2010improving,changyong2014log} and prior electrolyte modeling\cite{zohair2025smi}. Detailed metrics and the corresponding parity and loss plots appear in \textbf{Sup\-ple\-men\-ta\-ry Sections \ref{app:metrics_lic} and \ref{app:metrics_ic}}, \textbf{Sup\-ple\-men\-ta\-ry Tables \ref{tab:cv_results_lic} and \ref{tab:cv_results_ic}}, and \textbf{Sup\-ple\-men\-ta\-ry Figures \ref{fig:parity_plots}--\ref{fig:parity_cv_ic}}.

\begin{table}[htbp]
\caption{\textbf{Held-out CALiSol test performance with log-transformed (LIC) and direct (IC) conductivity targets.} Values are mean \(\pm\) sample standard deviation across five fitted models evaluated on the same 1,028 test observations. RMSE follows the evaluation scale stated in each row, whereas R\textsuperscript{2} is dimensionless.}
\label{tab:log_vs_ic}
\centering
\small
\renewcommand{\arraystretch}{1.2}
\setlength{\tabcolsep}{4pt}
\begin{tabular}{@{}lccc@{}}
\toprule
Training target & Evaluation scale & RMSE $\downarrow$ & R\textsuperscript{2} $\uparrow$ \\
\midrule
LIC & $\log_{10}(\mathrm{mS/cm})$ & 0.089\(\pm\)0.005 & 0.984\(\pm\)0.002 \\
IC & mS/cm & 0.609\(\pm\)0.092 & 0.980\(\pm\)0.006 \\
\bottomrule
\end{tabular}
\end{table}

\begin{figure}[tbp]
\centering
\includegraphics[width=\linewidth]{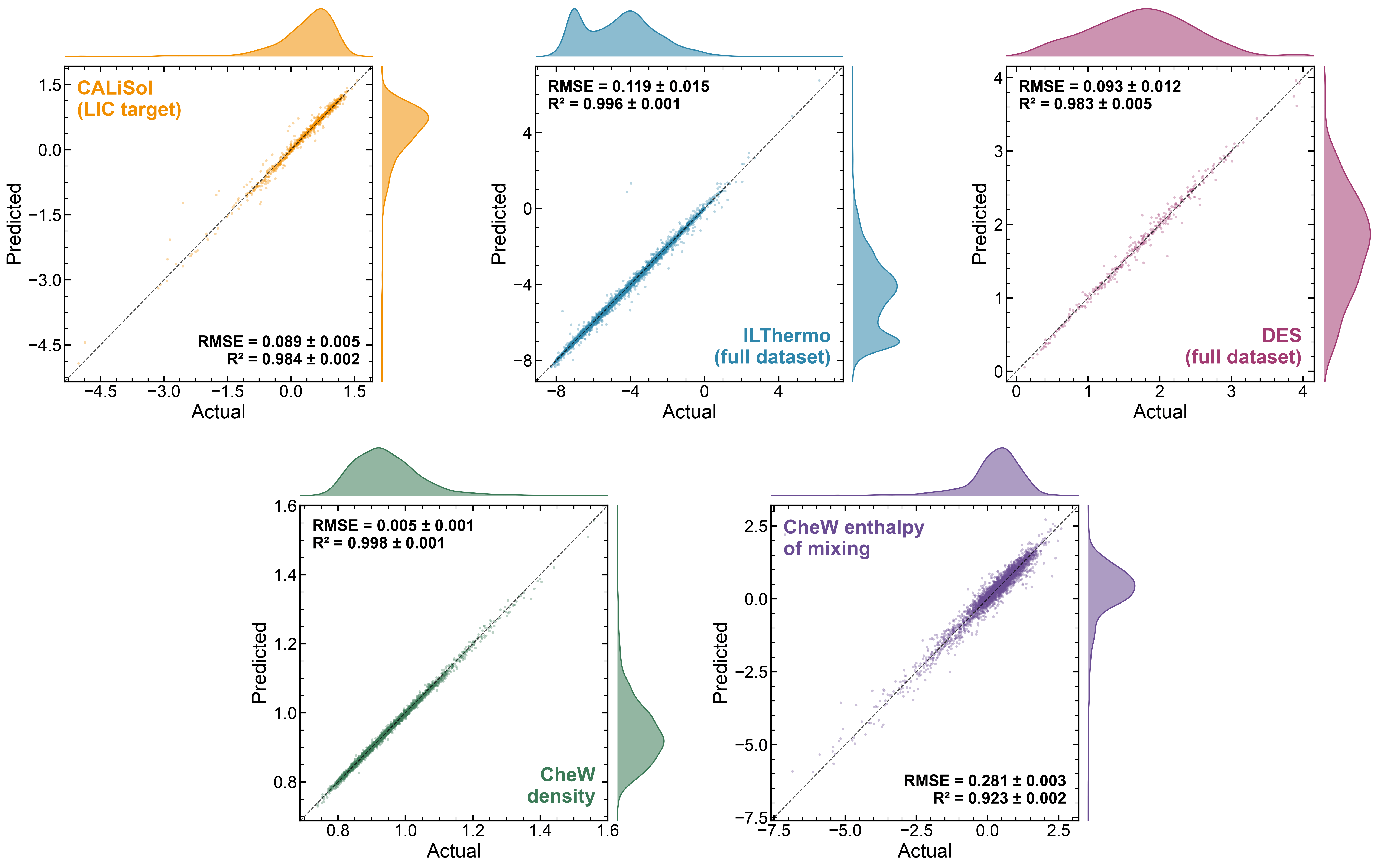}
\caption{\textbf{Test-set parity of PerForm across five mixture-property benchmarks.} The top row shows CALiSol conductivity, ILThermo viscosity and DES viscosity; the bottom row shows CheW density and enthalpy of mixing. Axes use $\log_{10}(\mathrm{mS/cm})$, $\ln(\mathrm{Pa\,s})$, $\log_{10}(\mathrm{mPa\,s})$, g/cm$^3$ and kJ/mol, respectively. Points show held-out test observations for fold 1, the dashed line shows where predictions match the dataset values, and marginal curves show kernel density estimates. Displayed RMSE and R\textsuperscript{2} values summarize test performance across all five fitted folds as mean \(\pm\) sample standard deviation, as in \textbf{Table~\ref{tab:benchmark}}.}
\label{fig:perform_mosaic}
\end{figure}

Across the five full property benchmarks, PerForm has the lowest mean RMSE on CALiSol, ILThermo, DES and CheW density (\textbf{Table~\ref{tab:benchmark}}; \textbf{Figure~\ref{fig:perform_mosaic}}). On CALiSol, its RMSE of 0.089 \(\pm\) 0.005 compares with 0.104 \(\pm\) 0.009 for AttentiveFP, the strongest evaluated baseline. PerForm reaches RMSE 0.119 \(\pm\) 0.015 on ILThermo, compared with 0.155 \(\pm\) 0.012 for AttentiveFP, and 0.093 \(\pm\) 0.012 on DES, compared with 0.125 \(\pm\) 0.009 for SMI-TED-IC. Relative to the strongest baseline on each dataset, these correspond to RMSE reductions of approximately 14\%, 23\% and 26\% for CALiSol, ILThermo and DES, respectively. On CheW density, PerForm and AttentiveFP are tied at the reported precision (0.005 \(\pm\) 0.001 g/cm\textsuperscript{3}), but PerForm has the lower unrounded mean. On CheW enthalpy, AttentiveFP has the lowest mean RMSE (0.274 \(\pm\) 0.013 kJ/mol), followed by PerForm (0.281 \(\pm\) 0.003).

\begin{table}[tbp]
\caption{\textbf{Comparison of PerForm and seven baselines across mixture-property benchmarks.} Values are test mean \(\pm\) sample standard deviation across five fitted models using identical splits within each dataset, with panels (a) and (b) reporting the full benchmarks and panel (c) the common subsets supported by all eight models. RMSE follows the target scales in \textbf{Sup\-ple\-men\-ta\-ry Table~\ref{tab:datasets}} and R\textsuperscript{2} is dimensionless, while bold and underline identify the best and second-best means using unrounded values. A dash denotes a model--dataset pair that the evaluated implementation could not represent.}
\label{tab:benchmark}
\centering\footnotesize
\renewcommand{\arraystretch}{1.25}\setlength{\tabcolsep}{3pt}
\textbf{(a) Full benchmarks: RMSE}

\begin{tabular}{@{}lccccc@{}}
\toprule
Model & CALiSol & ILThermo & DES & CheW density & CheW enthalpy \\
\midrule
XGBoost (2016) & 0.161\(\pm\)0.006 & 0.823\(\pm\)0.006 & 0.169\(\pm\)0.003 & 0.058\(\pm\)0.000 & 0.952\(\pm\)0.003 \\
AttentiveFP (2019) & \ul{0.104\(\pm\)0.009} & \ul{0.155\(\pm\)0.012} & 0.172\(\pm\)0.063 & \ul{0.005\(\pm\)0.001} & \textbf{0.274\(\pm\)0.013} \\
F-GCN (2023) & 0.153\(\pm\)0.004 & -- & 0.245\(\pm\)0.003 & 0.014\(\pm\)0.000 & 0.505\(\pm\)0.008 \\
MM-MoLFormer (2023) & 0.127\(\pm\)0.026 & 0.225\(\pm\)0.046 & 0.193\(\pm\)0.047 & 0.010\(\pm\)0.001 & 0.332\(\pm\)0.005 \\
MolSets-SAGE (2024) & 0.117\(\pm\)0.013 & -- & -- & -- & -- \\
SMI-TED-IC (2025) & 0.132\(\pm\)0.033 & -- & \ul{0.125\(\pm\)0.009} & 0.007\(\pm\)0.001 & 0.297\(\pm\)0.006 \\
GeoMix-TFN (2025) & 0.141\(\pm\)0.015 & -- & -- & -- & -- \\
\textbf{PerForm (Ours)} & \textbf{0.089\(\pm\)0.005} & \textbf{0.119\(\pm\)0.015} & \textbf{0.093\(\pm\)0.012} & \textbf{0.005\(\pm\)0.001} & \ul{0.281\(\pm\)0.003} \\
\bottomrule
\end{tabular}
\par\medskip

\textbf{(b) Full benchmarks: R\textsuperscript{2}}

\begin{tabular}{@{}lccccc@{}}
\toprule
Model & CALiSol & ILThermo & DES & CheW density & CheW enthalpy \\
\midrule
XGBoost (2016) & 0.946\(\pm\)0.004 & 0.822\(\pm\)0.003 & 0.944\(\pm\)0.002 & 0.654\(\pm\)0.001 & 0.114\(\pm\)0.005 \\
AttentiveFP (2019) & \ul{0.978\(\pm\)0.004} & \ul{0.994\(\pm\)0.001} & 0.935\(\pm\)0.053 & \ul{0.997\(\pm\)0.001} & \textbf{0.926\(\pm\)0.007} \\
F-GCN (2023) & 0.952\(\pm\)0.002 & -- & 0.881\(\pm\)0.002 & 0.981\(\pm\)0.001 & 0.751\(\pm\)0.008 \\
MM-MoLFormer (2023) & 0.966\(\pm\)0.014 & 0.986\(\pm\)0.006 & 0.923\(\pm\)0.038 & 0.989\(\pm\)0.002 & 0.892\(\pm\)0.003 \\
MolSets-SAGE (2024) & 0.972\(\pm\)0.006 & -- & -- & -- & -- \\
SMI-TED-IC (2025) & 0.963\(\pm\)0.018 & -- & \ul{0.969\(\pm\)0.004} & 0.996\(\pm\)0.001 & 0.914\(\pm\)0.004 \\
GeoMix-TFN (2025) & 0.959\(\pm\)0.009 & -- & -- & -- & -- \\
\textbf{PerForm (Ours)} & \textbf{0.984\(\pm\)0.002} & \textbf{0.996\(\pm\)0.001} & \textbf{0.983\(\pm\)0.005} & \textbf{0.998\(\pm\)0.001} & \ul{0.923\(\pm\)0.002} \\
\bottomrule
\end{tabular}
\par\medskip

\end{table}

\begin{table}[tbp]
\addtocounter{table}{-1}
\caption{\textbf{Comparison of PerForm and seven baselines (continued).} Common-subset results follow the conventions of panels (a) and (b).}
\centering\small
\textbf{(c) Common subsets}

\renewcommand{\arraystretch}{1.25}\setlength{\tabcolsep}{4pt}
\begin{tabular}{@{}lcccc@{}}
\toprule
Model & \shortstack{ILThermo-common\\RMSE} & R\textsuperscript{2} & \shortstack{DES-common\\RMSE} & R\textsuperscript{2} \\
\midrule
XGBoost (2016) & 0.760\(\pm\)0.004 & 0.810\(\pm\)0.002 & 0.183\(\pm\)0.007 & 0.896\(\pm\)0.008 \\
AttentiveFP (2019) & 0.141\(\pm\)0.004 & 0.993\(\pm\)0.000 & 0.183\(\pm\)0.006 & 0.896\(\pm\)0.006 \\
F-GCN (2023) & 0.367\(\pm\)0.009 & 0.955\(\pm\)0.002 & 0.234\(\pm\)0.005 & 0.830\(\pm\)0.007 \\
MM-MoLFormer (2023) & 0.205\(\pm\)0.023 & 0.986\(\pm\)0.003 & 0.210\(\pm\)0.049 & 0.857\(\pm\)0.066 \\
MolSets-SAGE (2024) & 0.158\(\pm\)0.008 & 0.992\(\pm\)0.001 & 0.168\(\pm\)0.019 & 0.912\(\pm\)0.021 \\
SMI-TED-IC (2025) & \textbf{0.123\(\pm\)0.012} & \textbf{0.995\(\pm\)0.001} & 0.150\(\pm\)0.010 & 0.930\(\pm\)0.009 \\
GeoMix-TFN (2025) & 0.293\(\pm\)0.105 & 0.969\(\pm\)0.024 & \ul{0.141\(\pm\)0.033} & \ul{0.936\(\pm\)0.030} \\
\textbf{PerForm (Ours)} & \ul{0.136\(\pm\)0.015} & \ul{0.994\(\pm\)0.001} & \textbf{0.102\(\pm\)0.010} & \textbf{0.968\(\pm\)0.007} \\
\bottomrule
\end{tabular}
\end{table}

On the common subsets, PerForm achieves the lowest mean RMSE for DES-common (0.102 \(\pm\) 0.010), compared with 0.141 \(\pm\) 0.033 for GeoMix-TFN. SMI-TED-IC leads on ILThermo-common with RMSE 0.123 \(\pm\) 0.012, followed by PerForm at 0.136 \(\pm\) 0.015. Across the full benchmarks and common subsets, PerForm ranks first or second by mean RMSE, while the strongest competing model varies across datasets. All seven dataset-specific baseline comparison figures, including the common-subset parity plots, are provided in \textbf{Sup\-ple\-men\-ta\-ry Section \ref{app:benchmarks}} and \textbf{Sup\-ple\-men\-ta\-ry Figures \ref{fig:baseline_calisol}--\ref{fig:baseline_des_common}}.

We assessed generalization to new compositions through a composition-overlap analysis, reported in \textbf{Sup\-ple\-men\-ta\-ry Section \ref{app:leakage_audit}} and \textbf{Sup\-ple\-men\-ta\-ry Table \ref{tab:leakage_audit}}, and a separate CALiSol leave-mixture-out experiment in which all temperature observations of each test composition were excluded from training and validation. PerForm retains RMSE 0.130 \(\pm\) 0.029 and R\textsuperscript{2} = 0.970 \(\pm\) 0.015 on 1,059 test observations, which indicates generalization to unseen compositions within the represented chemical domain. The salt-count analysis on full ILThermo further examines performance on mixtures with two and three salts (\textbf{Sup\-ple\-men\-ta\-ry Table \ref{tab:multisalt_audit}}).

\begin{figure}[tbp]
\centering
\includegraphics[width=0.9\linewidth]{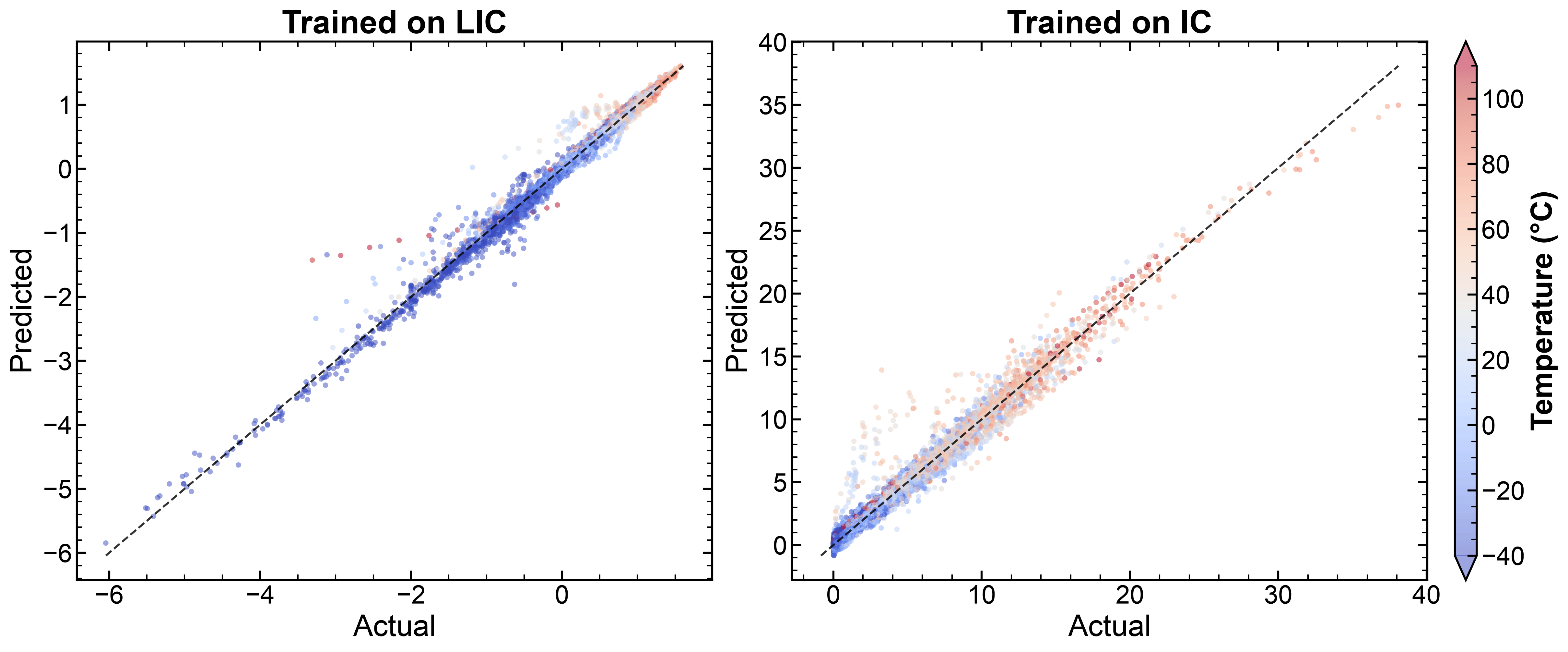}
\caption{\textbf{Temperature dependence in CALiSol predictions.} The LIC panel (left) uses $\log_{10}(\mathrm{mS/cm})$ and the IC panel (right) uses mS/cm, with each point colored by its recorded temperature in $^\circ$C. The shared color scale displays the temperature trend across observations of varying composition, and the dashed line shows where predictions match the dataset values.}
\label{fig:temperature_parity}
\end{figure}

Temperature is a primary variable for electrolyte conductivity, which in liquid electrolytes generally increases with temperature as viscosity decreases and ion mobility increases\cite{xu2004nonaqueous,ngai2011relaxation,kontogeorgis2018debye,zhang2020experimental}. Because CALiSol records span $-79.0$ to $204.3$ \textdegree C (\textbf{Sup\-ple\-men\-ta\-ry Table \ref{tab:dataset_splits}}), we examined the conductivity predictions as a function of temperature to assess how well PerForm captures this dependence across compositions; the model receives temperature through the learned gate described in Section~\ref{ssec:model_architecture}. Coloring the predictions by recorded temperature shows that PerForm reproduces the observed increase in conductivity with temperature across the CALiSol formulations (\textbf{Figure~\ref{fig:temperature_parity}}). Performance within temperature intervals is reported in \textbf{Sup\-ple\-men\-ta\-ry Section \ref{app:within_tbin}} and \textbf{Sup\-ple\-men\-ta\-ry Table \ref{tab:within_tbin}}.

\subsection{Contributions of model components and architectural choices}\label{contributions-of-model-components-and-architectural-choices}
\label{ssec:ablation}

The two CALiSol ablation studies in \textbf{Table~\ref{tab:ablation}} distinguish the contribution of each component from the mechanism used to process its inputs. Removing MOTIF increases RMSE from 0.089 \(\pm\) 0.005 to 0.227 \(\pm\) 0.044, while removing formulation attention increases it to 0.163 \(\pm\) 0.016. The inputs also contribute substantially: removing component-amount information gives RMSE 0.348 \(\pm\) 0.003, and removing temperature gives 0.628 \(\pm\) 0.005 with R\textsuperscript{2} = 0.190 \(\pm\) 0.012 (\textbf{Sup\-ple\-men\-ta\-ry Section \ref{app:ablation}}; \textbf{Sup\-ple\-men\-ta\-ry Figures \ref{fig:ablation_predictions} and \ref{fig:ablation_training}}). In the mechanism study described in \textbf{Sup\-ple\-men\-ta\-ry Section \ref{app:arch_ablations}}, replacing hard adjacency masking, multiplicative distance weighting, role-agnostic formulation attention or the learned gates with any of the tested alternatives increases mean RMSE relative to the full model.

\begin{table}[tbp]
\caption{\textbf{Component and mechanism ablations on CALiSol.} All variants use the LIC target, the same five folds and the same 1,028 held-out test observations, with full PerForm as the shared reference for both studies. Component ablations remove individual modules or inputs, whereas mechanism ablations retain the inputs and replace one design choice. Values are test mean \(\pm\) sample standard deviation, with RMSE on the LIC scale defined in \textbf{Sup\-ple\-men\-ta\-ry Table~\ref{tab:datasets}} and dimensionless R\textsuperscript{2}; variant definitions are provided in \textbf{Sup\-ple\-men\-ta\-ry Sections~\ref{app:ablation} and~\ref{app:arch_ablations}}.}
\label{tab:ablation}
\centering
\small
\renewcommand{\arraystretch}{1.2}
\setlength{\tabcolsep}{4pt}
\begin{tabular}{@{}lcc@{}}
\toprule
Variant & RMSE $\downarrow$ & R\textsuperscript{2} $\uparrow$ \\
\midrule
\multicolumn{3}{c}{\textit{Components}} \\
\textbf{Full} & \textbf{0.089\(\pm\)0.005} & \textbf{0.984\(\pm\)0.002} \\
No MOTIF & 0.227\(\pm\)0.044 & 0.891\(\pm\)0.040 \\
No formulation attention & 0.163\(\pm\)0.016 & 0.945\(\pm\)0.010 \\
No molar ratio & 0.348\(\pm\)0.003 & 0.752\(\pm\)0.005 \\
No temperature & 0.628\(\pm\)0.005 & 0.190\(\pm\)0.012 \\
Minimal model & 0.648\(\pm\)0.003 & 0.138\(\pm\)0.008 \\
Softmax (no ReLU) & 0.104\(\pm\)0.003 & 0.978\(\pm\)0.001 \\
\multicolumn{3}{c}{\textit{Mechanisms}} \\
Vanilla attention & 0.099\(\pm\)0.004 & 0.980\(\pm\)0.002 \\
Hadamard adjacency & 0.113\(\pm\)0.015 & 0.973\(\pm\)0.007 \\
Additive distance bias & 0.096\(\pm\)0.005 & 0.981\(\pm\)0.002 \\
Role-assigned formulation & 0.098\(\pm\)0.007 & 0.980\(\pm\)0.003 \\
Temperature concatenation & 0.125\(\pm\)0.011 & 0.968\(\pm\)0.006 \\
Molar-ratio concatenation & 0.129\(\pm\)0.013 & 0.966\(\pm\)0.007 \\
Deep Sets aggregator & 0.117\(\pm\)0.009 & 0.972\(\pm\)0.004 \\
\bottomrule
\end{tabular}
\end{table}

Replacing the formulation attention block with a Deep Sets aggregator\cite{zaheer2017deep}, while retaining the same MOTIF encoder, tests whether jointly processing the components adds value beyond symmetric pooling. This replacement raises RMSE to 0.117 \(\pm\) 0.009, approximately 32\% above the full model.

\subsection{Validation on unseen formulations}\label{validation-on-unseen-formulations}
\label{ssec:unseen_validation}

Cross-validation on CALiSol\cite{de2024calisol} measures performance on records from the same dataset as the training data, but it does not show how a model performs on electrolytes outside that dataset. To test whether a model trained on literature data predicts electrolytes prepared and measured independently in our laboratory, and how its performance changes for formulations whose salt--solvent systems and molecules it has never seen, we evaluated the five CALiSol models from the benchmark on twelve published electrolytes, which we prepared and measured at 25 \textdegree C (Section~\ref{ssec:conductivity_measurements}). These formulations combine lithium salts with the carbonates propylene carbonate (PC), diethyl carbonate (DEC), ethyl methyl carbonate (EMC) and dimethyl carbonate (DMC), the ethers tetrahydrofuran (THF), 1-methoxy-2-propoxyethane (MPE), 1,2-diethoxyethane (DEE), dimethoxymethane (DMM) and 1,2-dimethoxyethane (DME), and the fluorinated ethers bis(2,2,2-trifluoroethyl) ether (BTFE), 1,2-bis(2,2,2-trifluoroethoxy)ethane (F6DEE), 1,1,2,2-tetrafluoroethyl 2,2,3,3-tetrafluoropropyl ether (TTE) and 2,2,3,3-tetrafluoro-1,4-dimethoxybutane (FDMB). No model was trained, validated or tested on any of these formulations or their salt--solvent systems. The four systems that occur in CALiSol, LiBF\textsubscript{4} in PC, LiBF\textsubscript{4} in PC--DEC, LiPF\textsubscript{6} in PC and lithium bis(trifluoromethanesulfonyl)imide (LiTFSI) in DME, were removed with their 2,968 records before splitting (\textbf{Sup\-ple\-men\-ta\-ry Section \ref{app:dataset_construction}}), and seven of the solvents, MPE, DEE, DMM, F6DEE, FDMB, TTE and BTFE, are absent from CALiSol altogether. \textbf{Table~\ref{tab:unseen}} compares the mean of the five predictions with our measurement and, for reference, with the published value, while the predictions of the individual models are given in \textbf{Sup\-ple\-men\-ta\-ry Section \ref{app:unseen_validation}} and \textbf{Sup\-ple\-men\-ta\-ry Table \ref{tab:unseen_folds}}.

For the five carbonate-based electrolytes, the absolute error ranges from 0.18 to 0.76 mS/cm for measured conductivities between 1.58 and 5.61 mS/cm. For the three LiBF\textsubscript{4} electrolytes in PC and PC--DEC, the predictions lie within 0.18--0.42 mS/cm of our measurements. The fifth carbonate-based formulation is the high-entropy electrolyte 1 M lithium bis(fluorosulfonyl)imide (LiFSI) in EMC:DMC:DEC:TTE:BTFE\cite{Kim2023hee}, in which TTE and BTFE make up 85\% of the solvent volume, and its conductivity is predicted to within 0.58 mS/cm.

Among the ether-based electrolytes, LiFSI in THF is predicted to within 0.08 mS/cm, whereas the absolute error of the other six ranges from 1.04 to 10.95 mS/cm, with the largest error for LiTFSI in DME, a combination whose CALiSol records were held out although DME and LiTFSI each occur in other training formulations. These larger errors coincide with the sparse coverage of ether-based electrolytes in the training data, since 9,349 of the 10,280 CALiSol records contain a carbonate or ester solvent and the 19 records containing LiFSI all use ethylene carbonate and EMC without an ether.

\begin{table}[tbp]
\caption{\textbf{Ionic conductivity of twelve published electrolytes absent from training, measured in-house and predicted by PerForm.} Measurements and predictions are at 25 \textdegree C, whereas literature values are those reported in the cited source at the listed temperature. PerForm values are the mean \(\pm\) sample standard deviation of the five CALiSol models, and the absolute error is taken between the PerForm prediction and our measurement.}
\label{tab:unseen}
\centering
\footnotesize
\renewcommand{\arraystretch}{1.35}
\setlength{\tabcolsep}{4pt}
\begin{tabular}{@{}lccccc@{}}
\toprule
 &  & \multicolumn{3}{c}{\textbf{Ionic Conductivity (mS/cm)}} &  \\
\cmidrule(lr){3-5}
\textbf{Electrolyte Formulation} & \shortstack{\textbf{Literature}\\\textbf{T (\textdegree C)}} & \textbf{Literature} & \textbf{Measured} & \textbf{PerForm} & \shortstack{\textbf{Absolute Error}\\\textbf{(mS/cm)} \(\downarrow\)} \\
\midrule
\multicolumn{6}{c}{\emph{Carbonate-Based Electrolytes}} \\
7.836 PC : 1.693 DEC : 1.495 LiBF\textsubscript{4}\cite{ding2004electrolytic} & 19.5 & 2.21 & 2.40 & 2.74 \(\pm\) 0.38 & 0.34 \\
9.795 PC : 1.504 LiBF\textsubscript{4}\cite{ding2004electrolytic} & 29.4 & 2.73 & 1.90 & 2.32 \(\pm\) 0.19 & 0.42 \\
1.0 M LiBF\textsubscript{4} in PC\cite{qiao2018promising} & 25.4 & 0.15 & 3.10 & 3.28 \(\pm\) 0.27 & 0.18 \\
1 M LiPF\textsubscript{6} in PC\cite{fan2018nonflammable} & 25.0 & 5.40 & 5.61 & 6.37 \(\pm\) 0.37 & 0.76 \\
1 M LiFSI in EMC:DMC:DEC:TTE:BTFE\cite{Kim2023hee} & 25.0 & 1.59 & 1.58 & 1.00 \(\pm\) 0.86 & 0.58 \\
\midrule
\multicolumn{6}{c}{\emph{Ether-Based Electrolytes}} \\
0.9 M LiFSI in THF\cite{zhang2024oscillatory} & 25.0 & 19.79 & 12.50 & 12.42 \(\pm\) 2.58 & 0.08 \\
1 M LiFSI in MPE\cite{choi2025asymmetric} & 25.0 & 6.91 & 6.72 & 4.00 \(\pm\) 1.11 & 2.72 \\
3 M LiFSI in DEE\cite{chen2024hyperconjugation} & 25.0 & 8.11 & 8.23 & 2.21 \(\pm\) 0.32 & 6.02 \\
1.2 M LiFSI in F6DEE\cite{yu2022rational} & 25.0 & 4.48 & 4.72 & 1.05 \(\pm\) 0.74 & 3.67 \\
0.9 M LiFSI in DMM\cite{chen2024hyperconjugation} & 25.0 & 2.93 & 3.01 & 4.05 \(\pm\) 1.46 & 1.04 \\
1 M LiFSI in FDMB\cite{yu2020molecular} & 25.0 & 3.50 & 3.61 & 4.92 \(\pm\) 1.58 & 1.31 \\
1 M LiTFSI in DME\cite{yu2020molecular} & 25.0 & 16.40 & 16.10 & 5.15 \(\pm\) 1.46 & 10.95 \\
\bottomrule
\end{tabular}
\end{table}

\subsection{Analysis of learned moiety attention}\label{analysis-of-learned-moiety-attention}

Attention weights indicate which moiety pairs a trained encoder emphasizes when it builds a molecular representation, which can help relate learned representations to chemical structure. In HELENA, moiety-level attention patterns were related to known physicochemical trends across electrolyte molecules\cite{su2026helena}. We examine MOTIF attention for tetraethyl orthosilicate (TEOS)\cite{dudley1991conductivity}, 2-[2-(2,2-difluoroethoxy)ethoxy]-1,1,1-trifluoroethane (F5DEE)\cite{yu2022rational} and LiTFSI, which were chosen for their roles in electrolyte design as, respectively, a solid electrolyte interphase (SEI) modifier, a fluorinated ether solvent and a lithium salt relevant to multi-salt formulations, rather than sampled from CALiSol, in which F5DEE does not occur. The visualization, computed with a CALiSol-trained model, shows local attention concentrated on a restricted set of moiety pairs and broader variation in the global branch (\textbf{Sup\-ple\-men\-ta\-ry Section \ref{app:attention_visualization}}; \textbf{Sup\-ple\-men\-ta\-ry Figure \ref{fig:attention_full}}).

Because the adjacency mask and distance kernel impose some of the structure visible in these heatmaps, the attention patterns reflect the learned representation together with its structural priors. In the local branch, the mask permits attention only between a moiety and itself or its bonded neighbors, so the absence of weight on non-bonded pairs follows from the architecture, and the learned part is how weight is distributed among the permitted pairs. In the global branch, the distance kernel multiplies the non-negative query--key similarities by a factor that increases with topological distance, so part of the variation with distance is imposed by the kernel and the remainder reflects learned similarities. The heatmaps therefore show which interactions the trained encoder emphasizes, but not whether those interactions are needed for predictive performance, which the ablations in Section~\ref{ssec:ablation} test.

\section{Conclusions}\label{conclusions}
\label{sec:conclusions}

PerForm provides a hierarchical framework for mixture-property learning that combines moiety-level molecular representations with a role-agnostic formulation encoder. Across the tested benchmarks, this framework achieves state-of-the-art performance for conductivity, viscosity and density without pretraining or three-dimensional conformations. The CALiSol ablations connect this performance to both the molecular and the formulation levels of the hierarchy: RMSE increases when MOTIF is removed or when formulation attention, which models interactions among components, is replaced with a Deep Sets aggregator (Section~\ref{ssec:ablation}).

The public benchmarks establish applicability across different properties and formulation structures, including ionic-liquid mixtures with multiple salts and salt-free molecular mixtures. The in-house measurements extend the composition-disjoint evaluation of Section~\ref{property-prediction-and-compositional-generalization} to formulations prepared in the laboratory, where carbonate-based electrolytes absent from training were predicted to within 0.76 mS/cm of our measurements, while the larger errors for ether-based LiFSI electrolytes coincide with sparse ether coverage in the training data; extending this coverage requires additional data but no change to the role-agnostic architecture. Coupling the representation to additional property targets and further prospective measurements could extend PerForm to multi-objective materials design and closed-loop experimentation.

\section{Methods}\label{methods}
\label{sec:methods}

\subsection{Dataset sources and processing}\label{dataset-sources-and-processing}
\label{sec:data_methods}

Dataset preparation, molecular-structure corrections, target scales and row counts for the five prediction tasks of Section~\ref{public-mixture-benchmarks} are documented in \textbf{Sup\-ple\-men\-ta\-ry Section \ref{app:dataset_construction}}. Invalid or missing records and components outside the tokenizer's coverage were removed before splitting, and the CALiSol benchmark also excludes the four salt--solvent systems held out in Section~\ref{ssec:unseen_validation}.

Component structures were represented by canonical RDKit SMILES, treating a disconnected ionic compound as one salt component. Whereas ILThermo, DES and CheW provide source mole fractions that are normalized to sum to one, CALiSol retains published solvent ratios and salt concentrations in the weight, volume, mole, molality and molarity conventions documented in \textbf{Sup\-ple\-men\-ta\-ry Section \ref{app:dataset_construction}}. Each task is trained separately using LIC = $\log_{10}(\sigma/[\mathrm{mS/cm}])$ for CALiSol, $\ln(\eta/[\mathrm{Pa\,s}])$ for ILThermo, $\log_{10}(\eta/[\mathrm{mPa\,s}])$ for DES, density in g/cm$^3$ or enthalpy of mixing in kJ/mol.

\subsection{Moiety representation and graph construction}\label{moiety-representation-and-graph-construction}
\label{sec:tokenization_methods}

In Sections~\ref{sec:tokenization_methods}--\ref{ssec:formulation_encoder}, \(\oplus\) denotes concatenation along the feature dimension and \(\odot\) element-wise multiplication; gates marked \(\odot\) are realized by an MLP\(+\)Sigmoid block with output in \((0,1)^{d_{\text{model}}}\). We decompose each component molecule (identified by its SMILES string) into its constituent chemical moieties, which replace atoms as the units of the molecular graph. This process uses a tokenizer adapted from HELENA\cite{su2026helena}, with 49 predefined SMARTS patterns\cite{smarts_daylight} for functional groups (e.g., ``ether'', ``carbonyl''), ionic species and selected ring structures. For each molecule, the tokenizer generates a sequence of integer moiety tokens \(\mathbf{x} = (x_{1},\ldots,x_{M})\) for \(M\) moieties, a moiety-level adjacency matrix \(\mathbf{A} \in \{ 0,1\}^{M \times M}\) encoding which moieties are directly bonded, and a shortest-path distance matrix \(\mathbf{D} \in \text{Z}_{\geq 0}^{M \times M}\) capturing the topological distance between moiety pairs. Functional-group matches take priority over rings, and larger matches over smaller ones; a greedy pass selects non-overlapping moieties (\textbf{Sup\-ple\-men\-ta\-ry Algorithm \ref{alg:detection}}).

Ring structures not covered by the predefined SMARTS patterns receive additional tokens based on ring size. Moiety embeddings are learned during training using the vocabulary size determined during preprocessing. The dictionary is reproduced in \textbf{Sup\-ple\-men\-ta\-ry Table \ref{tab:app_smarts_dict}}; coverage and scope are discussed in \textbf{Sup\-ple\-men\-ta\-ry Sections \ref{app:algorithms} and \ref{app:smarts_dict}}.

\subsection{MOTIF molecular encoder}\label{motif-molecular-encoder}

The tokenized molecular graph is processed by \textbf{MOTIF}, a dual-branch attention block that learns context-aware moiety representations and consists of a stack of \(L\) identical MOTIF layers.

The moiety tokens \(\mathbf{x}\) are mapped through a learnable embedding table and scaled by \(\sqrt{d_{model}}\), after which dropout and a linear projection produce the initial representations \(\mathbf{H}^{(0)} \in \text{R}^{M \times d_{model}}\) supplied to the MOTIF layers. Each layer at depth \(l\) receives \(\mathbf{H}^{(l)}\) and processes it through a dual-attention mechanism.

The embedding is split along the channel dimension into two halves: \(\mathbf{H}^{(l)} \rightarrow \lbrack\mathbf{H}_{l}^{(l)};\mathbf{H}_{g}^{(l)}\rbrack\), where \(\mathbf{H}_{l},\mathbf{H}_{g} \in \text{R}^{M \times (d_{model}/2)}\). Both halves are processed by attention but with distinct, chemistry-motivated structural priors: the local branch enforces hard adjacency masking from \(\mathbf{A}\), while the global branch applies a multiplicative topological-distance kernel from \(\mathbf{D}\).

In the local branch, the first half, \(\mathbf{H}_{l}^{(l)}\), is processed by multi-head attention (MHA) that incorporates the chemical graph structure, with the attention for each head \(h\) given by:

\begin{equation}
\label{eq:1}
\text{head}_{l,h} = \text{softmax}\left( \frac{\mathbf{Q}_{l,h}\mathbf{K}_{l,h}^{T}}{\sqrt{d_{k}}} + \mathbf{A}' \right)\mathbf{V}_{l,h}
\end{equation}

where \(\mathbf{Q}_{l,h},\mathbf{K}_{l,h},\mathbf{V}_{l,h} = \mathbf{H}_{l}^{(l)}\mathbf{W}_{q,k,v}^{l,h}\). The binary adjacency matrix \(\mathbf{A} \in \{ 0,1\}^{M \times M}\) is transformed into an attention mask \(\mathbf{A}'\) defined as:

\begin{equation}
\label{eq:2}
A_{ij}' = \left\{ \begin{matrix}
0 & \text{if }i=j\text{ or }A_{ij} = 1 \\
 - \infty & \text{otherwise}
\end{matrix} \right.\ 
\end{equation}

Together with a padding mask set to \(- \infty\) for padding tokens, this mask restricts each moiety's attention to itself and its chemically bonded, non-padding neighbors.

In the global branch, the second half, \(\mathbf{H}_{g}^{(l)}\), is processed by an MHA mechanism where attention scores are weighted by a rescaled distance matrix \(\mathbf{D}'\) that increases monotonically with topological distance, biasing attention toward long-range interactions:

\begin{equation}
\label{eq:3}
D_{ij}' = \frac{1 + e}{1 + e^{1 - D_{ij}}}
\end{equation}

This shifted logistic equals \(1\) at \(D_{ij} = 0\) and saturates at \(1 + e\), giving a smooth, bounded distance bias.

\begin{equation}
\label{eq:4}
\text{head}_{g,h} = \text{softmax}\left( \frac{\text{ReLU}(\mathbf{Q}_{g,h}\mathbf{K}_{g,h}^{T}) \odot \mathbf{D}'}{\sqrt{d_{k}}} \right)\mathbf{V}_{g,h}
\end{equation}

where the ReLU enforces non-negative similarities, so that increasing the positive distance weight cannot make a negative similarity more negative. The ablations in Section~\ref{ssec:ablation} compare this multiplicative composition against vanilla attention, an additive distance bias inside softmax, and softmax-without-ReLU; all three underperform.

Within each branch \(b \in \{ l,g\}\), the per-head outputs are first concatenated and projected by a learned output matrix \(\mathbf{W}_{O}^{b}\):

\begin{equation}
\label{eq:5}
\mathbf{Z}_{b}\mspace{6mu} = \mspace{6mu}\text{Concat}(\text{head}_{b,1},\ldots,\text{head}_{b,H})\,\mathbf{W}_{O}^{b},\quad\quad b \in \{ l,g\}.
\end{equation}

The two branch outputs are then merged into a single per-moiety representation by channel-wise concatenation along the feature dimension and added to the layer's input via a residual connection followed by layer normalization:

\begin{equation}
\label{eq:6}
\begin{matrix}
\mathbf{H}_{att}\mspace{6mu} = \mspace{6mu}\text{LayerNorm}\left( \mathbf{H}^{(l)} + \text{Dropout}(\mathbf{Z}_{cat}) \right), \\
\text{where}\quad\mathbf{Z}_{cat}\mspace{6mu} = \mspace{6mu}\mathbf{Z}_{l} \oplus \mathbf{Z}_{g}\mspace{6mu} \equiv \mspace{6mu}\text{Concat}(\mathbf{Z}_{l},\mathbf{Z}_{g}).
\end{matrix}
\end{equation}

The result is then passed through a position-wise feed-forward network (FFN) with its own residual connection and layer normalization to produce the layer output:

\begin{equation}
\label{eq:7}
\mathbf{H}^{(l + 1)}\mspace{6mu} = \mspace{6mu}\text{LayerNorm}\left( \mathbf{H}_{att} + \text{Dropout}(\text{FFN}(\mathbf{H}_{att})) \right).
\end{equation}

After \(L\) MOTIF layers, the output \(\mathbf{H}^{(L)} \in \text{R}^{M \times d_{model}}\) contains the context-aware moiety embeddings.

\subsection{Formulation encoder and property prediction}\label{formulation-encoder-and-property-prediction}
\label{ssec:formulation_encoder}

The shared formulation encoder aggregates the \(N\) component representations and incorporates component amounts and temperature through Eqs.~\ref{eq:8}--\ref{eq:14}. The scalar \(r_j\) denotes the supplied amount of component \(j\); the molar-ratio encoder retains this name for the general amount gate, including CALiSol inputs in their published conventions.

For each molecule \(j\), the moiety embeddings \(\mathbf{H}_{j}^{(L)}\) from MOTIF are passed through a shared MLP, followed by residual addition and layer normalization:

\begin{equation}
\label{eq:8}
\mathbf{H}_{j}' = \text{LayerNorm}(\mathbf{H}_{j}^{(L)} + \text{MLP}_{s}(\mathbf{H}_{j}^{(L)}))
\end{equation}

where \(\text{MLP}_{s}\) consists of two linear layers separated by a GELU activation and is applied independently to each moiety, with the same parameters shared across all molecules in the formulation.

These transformed moiety embeddings are then aggregated via masked summation to produce a single molecule embedding:

\begin{equation}
\label{eq:9}
\mathbf{e}_{j} = \sum_{m = 1}^{M_{j}}\mathbf{h}_{j,m}'
\end{equation}

where \(\mathbf{h}_{j,m}' \in \text{R}^{d_{model}}\) is the \(m\)-th row of \(\mathbf{H}_{j}'\), corresponding to the embedding of the \(m\)-th moiety in molecule \(j\). This results in a sequence of \(N\) molecule embeddings \(\mathbf{E} = \lbrack\mathbf{e}_{1},\ldots,\mathbf{e}_{N}\rbrack^{T} \in \text{R}^{N \times d_{model}}\).

To encode composition, a single shared MLP with GELU activations and a final sigmoid acts independently on each scalar component amount in \(\mathbf{mr} \in \text{R}^{N}\), producing the corresponding row of \(\mathbf{G}_{mr} \in \text{R}^{N \times d_{model}}\). The molecule embeddings are then gated element-wise:

\begin{equation}
\label{eq:10}
\mathbf{E}' = \mathbf{E} \odot \mathbf{G}_{mr}
\end{equation}

where components with zero amount are explicitly masked to have zero gating weights.

The gated components are then combined through multi-head attention without positional encodings across the \(N\) molecule embeddings \(\mathbf{E}'\) to learn intermolecular interactions:

\begin{equation}
\label{eq:11}
\mathbf{Z}_{attn} = \text{MHA}(\mathbf{E}',\mathbf{E}',\mathbf{E}')
\end{equation}

where a key padding mask derived from \(\mathbf{mr} > 0\) prevents attention to molecules with zero amount. This is followed by a residual connection, dropout, and layer normalization:

\begin{equation}
\label{eq:12}
\mathbf{Z}_{form} = \text{LayerNorm}(\mathbf{E}' + \text{Dropout}(\mathbf{Z}_{attn}))
\end{equation}

The output \(\mathbf{Z}_{form} \in \text{R}^{N \times d_{model}}\) is reduced to a single vector \(\mathbf{z}_{pool} \in \text{R}^{d_{model}}\) by masked average pooling over molecules with non-zero amounts:

\begin{equation}
\label{eq:13}
\mathbf{z}_{pool} = \frac{1}{|\text{M}|}\sum_{j \in \text{M}}^{}\mathbf{z}_{form,j}
\end{equation}

where \(\text{M} = \{ j:\text{mr}_{j} > 0\}\) is the set of present molecules and \(\mathbf{z}_{form,j} \in \text{R}^{d_{model}}\) is the \(j\)-th row of \(\mathbf{Z}_{form}\).

The scalar temperature \(T\), expressed in kelvin, is passed through a temperature encoder comprising an MLP with GELU activations and a final \(\text{Sigmoid}\) activation to produce the gating vector \(\mathbf{g}_{temp} \in \text{R}^{d_{model}}\). This gate conditions the pooled representation to give the final formulation vector:

\begin{equation}
\label{eq:14}
\mathbf{z}_{final} = \mathbf{z}_{pool} \odot \mathbf{g}_{temp}
\end{equation}

\refstepcounter{theorem}\label{thm:perm_inv}
\textbf{Theorem \thetheorem{} (Set-Permutation Invariance of PerForm).}

Let \(f_{\text{PerForm}}\) denote the full framework. For any permutation \(\pi\) of the \(N\) molecule slots and any temperature T,

\[f_{\text{PerForm}}(\{(\text{mol}_{j},r_{j})\}_{j = 1}^{N},T) = f_{\text{PerForm}}(\{(\text{mol}_{\pi(j)},r_{\pi(j)})\}_{j = 1}^{N},T)\]

Each pre-pool step (MOTIF, the shared transformation MLP, molar-ratio gating via shared MLP, role-agnostic MHA with content-based padding mask from \(\mathbf{mr} > 0\)) is permutation-equivariant; masked mean pooling over \(\text{M} = \{ j:\text{mr}_{j} > 0\}\) collapses equivariance into invariance, and all subsequent operations act on the single pooled vector. A full proof is provided in \textbf{Sup\-ple\-men\-ta\-ry Section \ref{app:permutation_invariance}}.

The statement concerns deterministic evaluation with dropout disabled; during training, equality for a particular stochastic realization requires the dropout masks to be permuted consistently with the inputs.

This final, fully contextualized vector \(\mathbf{z}_{final}\) is passed through a two-layer MLP prediction head with GELU activation and dropout to regress a single scalar value \(\hat{y}\):

\begin{equation}
\label{eq:15}
\hat{y} = \mathbf{W}_{2} \cdot \text{Dropout}(\text{GELU}(\mathbf{W}_{1}\mathbf{z}_{final} + \mathbf{b}_{1})) + b_{2}
\end{equation}

where \(\mathbf{W}_{1} \in \text{R}^{(d_{model}/2) \times d_{model}}\), \(\mathbf{W}_{2} \in \text{R}^{1 \times (d_{model}/2)}\), and \(\mathbf{b}_{1},b_{2}\) are bias terms.

For the CALiSol target comparison, we train two separate models: one where \(\hat{y} = \text{IC}\) (direct conductivity in mS/cm) and one where \(\hat{y} = \text{LIC}\) (log-transformed conductivity). The other property tasks use the same scalar prediction head on their respective target scales.

\subsection{Training and computational implementation}\label{training-and-computational-implementation}
\label{sec:training_methods}

We trained PerForm with AdamW\cite{loshchilov2017decoupled} and a OneCycleLR schedule\cite{smith2018super}, selecting checkpoints by validation performance and stopping when that performance ceased to improve. The complete architecture, optimizer, augmentation and stopping settings are documented in \textbf{Sup\-ple\-men\-ta\-ry Section \ref{app:hyperparameters}} and \textbf{Sup\-ple\-men\-ta\-ry Table \ref{tab:hyperparameters}}, with recorded training time and memory use in \textbf{Sup\-ple\-men\-ta\-ry Section \ref{app:computational}} and \textbf{Sup\-ple\-men\-ta\-ry Table \ref{tab:runtime}}.

\subsection{Validation and generalization protocols}\label{validation-and-generalization-protocols}

For each full dataset, a row-level split with seed 42 fixes a 10\% held-out test set, while five-fold cross-validation partitions the remaining 90\% so that each fitted model uses approximately 72\% of all rows for training and 18\% for validation. Evaluation of the selected checkpoints on the shared test set gives the reported means and sample standard deviations across five fitted models. All models within a dataset use identical training, validation and test observations, with common-subset folds obtained by restricting the parent folds to supported rows. Per-fold conductivity results are reported in \textbf{Sup\-ple\-men\-ta\-ry Section \ref{app:cv_results}}.

For the composition-overlap analysis, rows were grouped by components and amounts, ignoring temperature, and test predictions were partitioned according to whether their composition appeared in that fold's training data. A separate CALiSol leave-mixture-out experiment split composition groups before assigning rows, making training, validation and test compositions disjoint. We also evaluated test predictions within temperature bins, and the three analyses are reported in \textbf{Sup\-ple\-men\-ta\-ry Sections \ref{app:leakage_audit} and \ref{app:within_tbin}}. Target standardization, where used by a baseline, uses training-fold statistics, and label-free molecular caches and vocabularies are constructed during preprocessing; test targets are not used for training or checkpoint selection.

\subsection{Baseline implementation and benchmarking}\label{baseline-implementation-and-benchmarking}
\label{sec:baseline_methods}

Seven baselines were fitted on the same dataset-specific splits and target scales as PerForm, and all reported scores were computed from these fits. The original model implementations were retained, with adapters supplying the fixed splits, complete formulation inputs and deterministic evaluation, as detailed in \textbf{Sup\-ple\-men\-ta\-ry Sections \ref{app:compatibility} and \ref{app:baseline_adaptations}}. Validation data select neural-model checkpoints, while XGBoost retains its fixed 100 boosting rounds.

XGBoost (2016)\cite{chen2016xgboost} used five composition-weighted descriptors: solvent oxygen fraction, fluorine-to-oxygen ratio, inorganic-to-organic atom ratio, salt carbon fraction, and temperature. Among the molecular-string models, MM-MoLFormer (2023)\cite{Soares2023} retained its molecular representation and pretrained tokenizer vocabulary, while SMI-TED-IC (2025)\cite{zohair2025smi} used the pretrained SMI-TED-Light checkpoint (289 million parameters). AttentiveFP (2019)\cite{xiong2019pushing} used graph-attention molecular representations, and MolSets-SAGE (2024)\cite{zhang2024learning} used GraphSAGE representations with separate solvent and salt inputs; F-GCN (2023)\cite{Sharma2023} retained its frozen pretrained molecular graph encoders and trained the formulation head. GeoMix-TFN (2025)\cite{li2025geometric} used Tensor Field Networks and three-dimensional conformers generated for each solvent and salt molecule, making it the only evaluated model that requires three-dimensional input.

Because a model was trained on a dataset only when it could represent every row (Section~\ref{public-mixture-benchmarks}), eight models were trained on CALiSol and both common subsets, six on DES and both CheW tasks, and four on full ILThermo, restrictions that describe the implementations evaluated here.

\subsection{Attention analysis}\label{attention-analysis}
\label{sec:attention_methods}

Attention weights from the CALiSol-trained model were extracted from the final MOTIF layer (\(L = 4\)) and averaged over six heads for TEOS, F5DEE and LiTFSI. The resulting heatmaps are reported in \textbf{Sup\-ple\-men\-ta\-ry Section \ref{app:attention_visualization}} and \textbf{Sup\-ple\-men\-ta\-ry Figure \ref{fig:attention_full}}, with separate color scales for local and global attention.

\subsection{Ionic conductivity measurements}\label{ionic-conductivity-measurements}
\label{ssec:conductivity_measurements}

Lithium bis(fluorosulfonyl)imide (LiFSI, 99.9\%) was purchased from Arkema. Lithium tetrafluoroborate (LiBF\textsubscript{4}, 99.9\%) from Sigma-Aldrich was dried at 70~\textdegree C for 24~h. Battery-grade 1,2-dimethoxyethane (DME, 99.5\%), diethoxymethane (DEM), propylene carbonate (PC), and diethyl carbonate (DEC) from Sigma-Aldrich were used as received.

The twelve formulations in Section~\ref{ssec:unseen_validation} were chosen from published electrolytes and restricted to components available in our laboratory. Each formulation was prepared in an argon-filled glovebox, and its conductivity was measured at room temperature (25 \textdegree C) in a two-electrode Swagelok cell with polished stainless-steel electrodes (1 cm\textsuperscript{2} area, 1 mm separation) and no separator. A Biologic VSP potentiostat measured resistance \(R\) at 500\,kHz, from which conductivity was calculated as \(\sigma = k/R\). The cell constant \(k\) was calibrated using 1\,M LiFSI in DME, assuming 15\,mS/cm conductivity.

\subsection{Implementation and environment}\label{implementation-and-environment}

PerForm was implemented in Python 3.12.14 with PyTorch 2.13.0 and PyTorch Geometric 2.7.0 and trained on NVIDIA GPUs with CUDA 12.9. RDKit 2026.03.5 was used for SMILES canonicalization, SMARTS substructure matching and conformer generation, NetworkX 3.6.1 for moiety-level shortest-path distances, and NumPy 2.5.2 and pandas 3.0.5 for data handling. Evaluation metrics were computed with scikit-learn 1.9.0. XGBoost 3.4.1 provided the gradient-boosting baseline, and the other baselines were run in their original PyTorch or TensorFlow environments. Figures were generated with Matplotlib 3.11.1, using SciPy 1.18.0 for kernel density estimates.

\section*{Data and Software Availability}\label{data-availability}

The public datasets are available from the cited CALiSol, ILThermo/CheMixHub, DES and CheW sources. The code, the conductivity measurements of the twelve electrolytes prepared in-house and the SMILES of all compounds are provided on GitHub at https://\allowbreak github.com/\allowbreak lmondonico/\allowbreak bao-cui-perform under the MIT License, except for third-party baseline code, which keeps its original licenses. The trained model weights and all results are deposited on Zenodo at https://\allowbreak doi.org/\allowbreak 10.5281/\allowbreak zenodo.24574337 under the CC BY 4.0 license.

\section*{Supporting Information}

The Supporting Information contains model and tokenization details, dataset preprocessing and splits, baseline adaptations, additional benchmark and ablation results, attention maps and hyperparameters.

\section*{Acknowledgements}\label{acknowledgements-1}

This project was performed on a 741GE-TNRT workstation with 4\(\times\) NVIDIA RTX 6000 Ada GPUs provided by Supermicro Computer Inc. (980 Rock Ave, San Jose, CA 95131, United States). This work is also supported by the US Department of Energy, under the Assistant Secretary for Energy Efficiency and Renewable Energy, Office of Vehicle Technologies, Battery Materials Research (BMR) Program, and by the Battery500 Consortium, under contract DE-AC02-76SF00515. L.M. acknowledges support from the Stanford HAI Data Science Scholars Program.

\textbf{AI disclosure:} During the preparation of this work, the authors used Claude (Anthropic) to assist with structural organization, readability improvements, and proofreading. After using this tool, the authors reviewed and edited the content as necessary and take full responsibility for the content of the published work.

\section*{Author contributions}\label{author-contributions}

L.M. designed the model architecture, trained the model, and performed ablation, interpretability and inference studies. J.F. conducted the ionic conductivity measurements. R.L. assisted with data analysis and model training. All authors discussed and analyzed the data. L.M. wrote the manuscript, and all authors contributed to its editing and revision. Z.B. and Y.C. supervised the project in all aspects.

\section*{Competing interests}\label{competing-interests}

The authors declare no competing financial interest.

\bibliography{references}



\section*{Supplementary material}

# Predicting Multicomponent Mixture Properties with Hierarchical Representation Learning

## SUPPLEMENTARY INFORMATION


Luca Mondonico, Jacob Florian, Ryan Lam
Yi Cui, Zhenan Bao[*]

Stanford University



[*]Corresponding author: zbao@stanford.edu

# Contents

# S1 Model Architecture and Theory

## S1.1 Tokenization coverage

Because PerForm encodes every component through its moieties, the tokenizer must represent each molecule that occurs in the benchmarks. The procedure described in **main Section 4.2** (*Moiety representation and graph construction*) and **Supplementary Algorithm S1** covers all 831 unique components retained across the public benchmarks, with molecules outside its supported representation removed during the preprocessing described in **Supplementary Section S2.1**.

**Supplementary Algorithm S1**
**Moiety-Based Molecular Tokenization.**

**Input:** Molecule $M$, moiety dictionary $\mathcal{D}$<br>
**Output:** Non-overlapping moieties $\mathcal{S}$<br>
$\mathcal{F} \leftarrow \emptyset$ # Functional group matches<br>
$\mathcal{R} \leftarrow \emptyset$ # Ring system matches<br>
**for** each $(name, smarts) \in \mathcal{D}$ **do**<br>
    Find all substructures matching $smarts$ in $M$ # Detect functional groups<br>
    Add matches to $\mathcal{F}$ (excluding backbone carbons)<br>
**end for**<br>
$\mathcal{R} \leftarrow \text{DetectRingSystems}(M)$ # Detect ring systems<br>
Sort $\mathcal{F} \cup \mathcal{R}$ by priority: functional groups $>$ rings, larger $>$ smaller # Resolve overlaps<br>
$\mathcal{S} \leftarrow$ greedily select non-overlapping moieties in priority order<br>
**return** $\mathcal{S}$

### S1.2 Moiety SMARTS dictionary

**Supplementary Table S1** lists the 49 moiety names and SMARTS[1] expressions in a dictionary that builds on the 36 definitions developed for HELENA,[2] adding 13 patterns for ionic species and functional groups encountered in the public benchmarks. The ring-size tokens described in **main Section 4.2** are generated separately from this fixed dictionary.

**Supplementary Table S1: Moiety dictionary and corresponding SMARTS patterns.** Expressions are transcribed directly from the tokenizer dictionary.

| Moiety name | SMARTS pattern |
|---|---|
| `methyl` | `[CX4H3]` |
| `secondary_carbon` | `[#6X4H2]` |
| `tertiary_carbon` | `[#6X4H1]` |
| `quaternary_carbon` | `[#6X4H0]` |
| `alkene` | `[CX3]=[CX3]` |
| `benzene` | `c1ccccc1` |
| `naphthalene` | `c12ccccc1cccc2` |
| `ether` | `[OX2]` |
| `carbonyl` | `[C](=O)` |
| `carboxylate` | `[CX3](=O)[O-]` |
| `carbonate_ester` | `[#6][OX2]C(=O)[OX2][#6]` |
| `trivalent_nitrogen` | `[NX3]` |
| `amide` | `[NX3][CX3](=[OX1])[#6]` |
| `nitrile` | `[NX1]#[CX2]` |
| `disulfide` | `[SX2;!$([S-])][SX2;!$([S-])]` |
| `trisulfide` | `[SX2;!$([S-])][SX2;!$([S-])][SX2;!$([S-])]` |
| `sulfinyl` | `[SX3](=O)` |
| `sulfonyl` | `[SX4](=O)(=O)` |
| `phosphoryl` | `[P](=O)` |
| `cyclotriphosphazene` | `[N]1=P[N]=P[N]=P1` |
| `trigonal_borate` | `[BX3](O)(O)O` |
| `silyl` | `[SiX4]` |
| `fluoro` | `[FX1]` |
| `chloro` | `[ClX1]` |
| `perchlorate_chlorine` | `[ClX4]` |
| `bromo` | `[BrX1]` |
| `iodo` | `[IX1]` |
| `ammonium_ion` | `[NX4+]` |
| `arsenide_ion` | `[As-]` |
| `boride_ion` | `[B-]` |
| `lithium_cation` | `[Li+]` |
| `nitrogen_anion` | `[N-]` |
| `oxygen_anion` | `[O-]` |
| `phosphorus_anion` | `[P-]` |
| `sulfur_anion` | `[S-]` |
| `nitrate_ion` | `[N+](=O)([O-])[O-]` |
| `sodium_cation` | `[Na+]` |
| `potassium_cation` | `[K+]` |
| `zinc_cation` | `[Zn+2]` |
| `chloride_anion` | `[Cl-]` |
| `bromide_anion` | `[Br-]` |
| `iodide_anion` | `[I-]` |
| `phosphorus_cation` | `[PX4+]` |
| `nitro` | `[N+](=[OX1])[O-]` |
| `imine` | `[CX3]=[NX2+0]` |
| `charged_imine` | `[CX3]=[NX3+]` |
| `carbon_anion` | `[C-]` |
| `oxygen_on_aromatic_carbon` | `[$([OX1]=[c])]` |
| `neutral_divalent_sulfur` | `[SX2+0;!$([S]=*)]` |

### S1.3 Permutation invariance

PerForm is designed to be permutation invariant with respect to the ordering of molecules in a formulation, reflecting the physical requirement that a mixture property depend on chemical composition and component amounts rather than the arbitrary order in which components are listed.

The formal statement of Theorem 1 in **main Section 4.4** is restated here. Let $f_{\text{PerForm}}$ denote the full framework. For any formulation at temperature $T$ with $N$ molecule slots, where slot $j$ contains a molecule with component amount $r_j$, and for any permutation $\pi$ of the molecule slots,

$$f_{\text{PerForm}}(\{(\text{mol}_1, r_1), \ldots, (\text{mol}_N, r_N)\}, T) = f_{\text{PerForm}}(\{(\text{mol}_{\pi(1)}, r_{\pi(1)}), \ldots, (\text{mol}_{\pi(N)}, r_{\pi(N)})\}, T). \tag{S1}$$

A function $f : \mathcal{X}^N \to \mathbb{R}$ is *permutation invariant* if for any permutation $\pi$ of $\{1, \ldots, N\}$:

$$f(x_1, \ldots, x_N) = f(x_{\pi(1)}, \ldots, x_{\pi(N)}) \tag{S2}$$

Permutation invariance can be achieved by composing *permutation-equivariant* transformations with a *permutation-invariant* aggregation.[3] A function $h : \mathcal{X}^N \to \mathcal{Y}^N$ is permutation-equivariant if:

$$h(x_{\pi(1)}, \ldots, x_{\pi(N)}) = \big((h(x_1, \ldots, x_N))_{\pi(1)}, \ldots, (h(x_1, \ldots, x_N))_{\pi(N)}\big) \tag{S3}$$

If $h$ is equivariant and $g$ is invariant (e.g., sum or mean), composing them removes the dependence on ordering, so $g \circ h$ is invariant:

$$g(h(x_{\pi(1)}, \ldots, x_{\pi(N)})) = g((h(x_1, \ldots, x_N))_{\pi(1)}, \ldots, (h(x_1, \ldots, x_N))_{\pi(N)}) = g(h(x_1, \ldots, x_N)) \tag{S4}$$

where the last equality holds because $g$ is permutation-invariant: for any permutation $\pi$ and any $\mathbf{y} = (y_1, \ldots, y_N)$, we have $g(y_{\pi(1)}, \ldots, y_{\pi(N)}) = g(y_1, \ldots, y_N)$, a condition that summation and averaging satisfy because addition is commutative.

PerForm follows this construction by making all operations before aggregation permutation-equivariant and then applying permutation-invariant pooling. The shared molecular encoder, molar-ratio scaling and formulation attention preserve the correspondence between input molecules and output representations, as shown step by step in the remainder of this section.

All molecules pass through the same shared MOTIF block and transformation MLP, without molecule-specific parameters or positional encodings, so each molecule $j$ is processed according to

$$\mathbf{H}'_j = \text{LayerNorm}(\mathbf{H}_j^{(L)} + \text{MLP}_s(\mathbf{H}_j^{(L)})) \tag{S5}$$

where $\text{MLP}_s$ applies two linear layers separated by a GELU activation independently to each moiety, with parameters shared across molecules. The transformed moiety representations are pooled to obtain the molecular embedding,

$$\mathbf{e}_j = \sum_{m=1}^{M_j} \mathbf{h}'_{j,m} \tag{S6}$$

where $M_j$ is the number of moieties in molecule $j$ and $\mathbf{h}'_{j,m}$ denotes the $m$-th row of $\mathbf{H}'_j$. Since the same encoder processes all molecules independently, the mapping to $(\mathbf{e}_1, \ldots, \mathbf{e}_N)$ is equivariant: permuting the input molecules permutes the output embeddings correspondingly.

The resulting molecular embedding is then scaled independently by a gate computed from its own component amount through element-wise multiplication,

$$\mathbf{e}'_j = \mathbf{e}_j \odot \mathbf{g}_{mr,j} \tag{S7}$$

where the gating weights $\mathbf{g}_{mr,j} = \text{MLP}(r_j)$ depend only on that molecule's component amount $r_j$, not its position. Since each $(r_j, \mathbf{e}_j)$ pair is processed independently by a shared MLP, the operation is equivariant: permuting the molecules and their amounts together yields a correspondingly permuted output.

In the implementation, the molar-ratio encoder is a *single* shared MLP $\phi : \mathbb{R} \to \mathbb{R}^{d_{model}}$ applied independently to each scalar component amount:

$$\mathbf{g}_{mr,j} = \phi(r_j), \quad j = 1, \ldots, N. \tag{S8}$$

Stacking these row-wise yields the gating matrix $\mathbf{G}_{mr} \in \mathbb{R}^{N \times d_{model}}$ with $j$-th row $\mathbf{g}_{mr,j}$, and the gated embeddings can be written as $\mathbf{E}' = \mathbf{E} \odot \mathbf{G}_{mr}$. Because $\phi$ is shared and applied element-wise, any permutation of the pairs $(\mathbf{e}_j, r_j)$ induces the same permutation of the pairs $(\mathbf{e}_j, \mathbf{g}_{mr,j})$, preserving permutation equivariance.

Formulation-level multi-head attention subsequently operates on the molecules as an unordered set, using self-attention without positional encodings to preserve permutation equivariance.[4] Let $\mathbf{E}' = [\mathbf{e}'_1, \ldots, \mathbf{e}'_N]^T \in \mathbb{R}^{N \times d_{model}}$ denote the matrix of gated molecule embeddings. For any permutation $\pi$, let $\mathbf{E}'_\pi$ denote the matrix with rows permuted according to $\pi$. Then:

$$\text{Attn}(\mathbf{E}'_\pi) = [\text{Attn}(\mathbf{E}')]_\pi \tag{S9}$$

where $[\cdot]_\pi$ denotes permuting the rows of the output matrix by $\pi$. The key padding mask, constructed solely from $\{r_j > 0\}$, is content-based rather than position-based, preserving equivariance. Let $\mathbf{Z}_{attn} \in \mathbb{R}^{N \times d_{model}}$ denote the attention output. The residual connection $\mathbf{Z}_{form} = \text{LayerNorm}(\mathbf{E}' + \text{Dropout}(\mathbf{Z}_{attn}))$ maintains equivariance since both $\mathbf{E}'$ and $\mathbf{Z}_{attn}$ are equivariant and their element-wise sum is equivariant.

These equivariant representations are aggregated by masked mean pooling, whose permutation invariance follows from the commutativity of addition,

$$\mathbf{z}_{pool} = \frac{1}{|\mathcal{M}|} \sum_{j \in \mathcal{M}} \mathbf{z}_{form,j} \tag{S10}$$

where $\mathcal{M} = \{j : r_j > 0\}$ is the set of present molecules and $\mathbf{z}_{form,j} \in \mathbb{R}^{d_{model}}$ is the $j$-th row of $\mathbf{Z}_{form}$.

The global temperature encoding is applied uniformly to the pooled representation $\mathbf{z}_{pool}$, which is already invariant, so the subsequent temperature gating and prediction MLP preserve invariance.

The formal statement therefore follows: all operations before pooling are permutation-equivariant, so reordering the input molecules reorders the corresponding representations, and masked mean pooling over $\mathcal{M} = \{j : r_j > 0\}$ maps these representations to the same vector regardless of their order.

### S1.4 Model complexity and parameter justification

PerForm contains approximately 6.37 million trainable parameters, with the CALiSol configuration summarized in **Supplementary Table S2** and small differences across datasets arising from the token vocabulary and its embedding table. Molecular-encoder and shared-transformation weights are reused across all components, so the model size does not grow with the number of molecules in a formulation. Supervision is provided at the formulation-property level, with shared molecular representations learned across training formulations containing each component.

**Supplementary Table S2: PerForm parameter breakdown for CALiSol.** Trainable parameters are grouped by model component, with percentages rounded independently.

| Component | Parameters | Percentage |
| --- | --- | --- |
| MOTIF | 4,575,372 | 71.9% |
| Formulation attention | 1,068,120 | 16.8% |
| Prediction head | 133,645 | 2.1% |
| Molar-ratio encoder | 37,828 | 0.6% |
| Temperature encoder | 18,148 | 0.3% |
| Shared molecule transform | 534,576 | 8.4% |
| **Total** | **6,367,689** | **100.0%** |

Of these parameters, approximately 5.11 million belong to the molecular encoder and shared molecule transformation, while the remaining weights implement formulation attention, amount and temperature encoding, and property regression. Component and mechanism ablations evaluate the contribution of these choices in **Supplementary Sections S3.5 and S3.6**.

# S2 Public Datasets and Benchmark Scope

For the five full prediction benchmarks and two common subsets, we distinguish individual property observations from chemical compositions and systems: a row records a property at a specified composition and temperature, a composition identifies the components together with their amounts, and a system identifies the component set without amounts. Salt counts refer to ionic compounds, including disconnected cation–anion SMILES represented as one component.

## S2.1 Dataset sources, preprocessing and coverage

We prepared CALiSol-23[5] by excluding 523 rows with missing conductivity, 32 with zero conductivity, three with conductivity at or below $1.8 \times 10^{-15}$ mS/cm, and one with negative salt concentration. LiTFSI SMILES containing a covalent Li–N bond were corrected in 153 retained rows, and missing lithium was restored in 13 LiPDI rows. Of the 13,248 eligible rows, 2,968 belonging to four salt–solvent systems that contain formulations measured in-house (**main Section 2.5**) were held out before splitting: $LiBF_4$ in PC–DEC (2,341), $LiBF_4$ in PC (304), $LiPF_6$ in PC (297), and LiTFSI in DME (26). All CALiSol benchmark, ablation and target-comparison runs use the remaining 10,280 rows. Solvent ratios retain their published weight (7,760 rows), volume (1,365) or mole (1,155) convention; salt concentration is reported in mol/kg (7,544) or mol/L (2,736).

Viscosity measurements from NIST ILThermo,[6,7] assembled for mixture-property prediction in CheMixHub,[8] form the ILThermo benchmark. We removed 277 rows without a viscosity unit, 1,397 containing a molecule outside dictionary coverage, and 4,305 exact duplicate records, leaving 69,983 rows comprising 2,573 salt-free observations, 54,705 with one salt, 12,488 with two salts and 217 with three salts. Pure-component observations are retained alongside binary and ternary mixtures, with the target defined as the natural logarithm of viscosity in Pa s.

For DES viscosity, we use a curated version of the experimental dataset of Makarov and Kolker,[9] which reports measurements for binary deep eutectic solvents. We excluded 56 rows containing unsupported molecules, 34 with a net-charged component lacking an unambiguous correction, and 25 two-salt rows outside the adopted DES scope, while guanidinium hydrochloride SMILES were corrected in nine retained rows. The resulting 3,325 records of binary formulations comprise 2,720 with one salt and 605 with two neutral components, with the target defined as $\log_{10}$ viscosity in mPa s.

The CheW density and enthalpy-of-mixing benchmarks use the mixture dataset published by Chew et al.,[10] whose targets are molecular-dynamics simulation results evaluated at 300 K. Removing 509 benzothiazole-containing rows outside dictionary coverage leaves 29,633 salt-free compositions containing one to five components, shared by the density task in $g/cm^3$ and the enthalpy-of-mixing task in kJ/mol. Because each composition occurs once, the random row split also separates compositions.

Across datasets, targets retain the source values apart from the logarithmic transformations stated in **main Section 4.1**. The retained domain contains 831 distinct components, with chemical coverage summarized in **Supplementary Table S3** and fold sizes and temperature ranges in **Supplementary Table S4**.

**Supplementary Table S3: Dataset coverage and target scales after preprocessing.** Salts and Components give the per-row ranges, with component counts including all present neutral and salt components, and the CheW density and enthalpy tasks share the same set of compositions.

| Dataset | Target unit | Rows | Compositions | Systems | Molecules | Salts | Components |
| --- | --- | --- | --- | --- | --- | --- | --- |
| CALiSol | $\log_{10}(\mathrm{mS/cm})$ | 10,280 | 4,110 | 137 | 50 | 1 | 2–5 |
| ILThermo | $\ln(\mathrm{Pa\,s})$ | 69,983 | 14,073 | 1,648 | 664 | 0–3 | 1–3 |
| DES | $\log_{10}(\mathrm{mPa\,s})$ | 3,325 | 477 | 241 | 154 | 0–1 | 2 |
| CheW density | $g/cm^3$ | 29,633 | 29,633 | 18,914 | 80 | 0 | 1–5 |
| CheW enthalpy | kJ/mol | 29,633 | 29,633 | 18,914 | 80 | 0 | 1–5 |
| ILThermo-common | $\ln(\mathrm{Pa\,s})$ | 44,966 | 9,731 | 947 | 485 | 1 | 2–3 |
| DES-common | $\log_{10}(\mathrm{mPa\,s})$ | 2,358 | 330 | 148 | 109 | 1 | 2 |

**Supplementary Table S4: Fold sizes and temperature coverage.** Training and validation counts give the range over five folds, while each dataset has one test set shared by every fold and trained model. Common-subset folds inherit the assignments of retained rows from their parent dataset.

| Dataset | Train rows | Validation rows | Test rows | Temperature ($^\circ$C) |
|---|---|---|---|---|
| CALiSol | 7,401–7,402 | 1,850–1,851 | 1,028 | $-79.0$ to $204.3$ |
| ILThermo | 50,387–50,388 | 12,596–12,597 | 6,999 | $-74.9$ to $288.6$ |
| DES | 2,393–2,394 | 598–599 | 333 | $5.0$ to $105.0$ |
| CheW (both tasks) | 21,335–21,336 | 5,333–5,334 | 2,964 | 26.85 (300 K) |
| ILThermo-common | 32,278–32,376 | 8,012–8,110 | 4,578 | $-1.0$ to $160.0$ |
| DES-common | 1,689–1,713 | 415–439 | 230 | $5.0$ to $105.0$ |

### S2.2 Input compatibility and common subsets

The evaluated SMI-TED-IC, F-GCN, MolSets-SAGE and GeoMix-TFN implementations have a single salt input, with MolSets-SAGE and GeoMix-TFN also requiring exactly one salt and at least one neutral component. GeoMix-TFN supports H, Li, B, C, N, O, F, Si, P, S, Cl and As and requires a three-dimensional structure for every component, while F-GCN accepts at most six components, a limit exceeded by none of the retained rows. The molecular-string implementations, MM-MoLFormer and SMI-TED-IC, also accept at most 202 tokens per input; every retained formulation fits within this limit with all of its components included. These input restrictions determine which model–dataset pairs can be evaluated without changing the input structure of the baseline models.

The common subsets are restricted to formulations with exactly one salt, at least one neutral component, GeoMix-supported elements and constructible three-dimensional structures for all components. Hexacoordinate centers other than the supported $PF_6^-$ and $AsF_6^-$ cases prevent structure construction, which excludes 65 ILThermo rows containing the tris(pentafluoroethyl)trifluorophosphate anion ($[FAP]^-$). ILThermo-common retains 44,966 rows and DES-common 2,358 rows, approximately 64% and 71% of their parent datasets, respectively, while all CALiSol benchmark rows already meet the common-input requirements. **Supplementary Table S5** summarizes the full-dataset exclusions, whose counts can overlap when a row fails more than one compatibility requirement.

**Supplementary Table S5: Full-dataset compatibility exclusions.** Counts are the number of distinct rows not representable by the indicated implementation. These model–dataset pairs are marked with a dash in **main Table 2**, and all-model comparisons use the common subsets. The input requirements and supported elements of each implementation are given in **Supplementary Section S2.2**.

| Dataset | Model | Unsupported rows | Reason |
|---|---|---|---|
| ILThermo | F-GCN / SMI-TED-IC | 12,705 | More than one salt (single-salt input) |
| ILThermo | MolSets-SAGE | 18,423 | No salt, more than one salt, or no neutral component |
| ILThermo | GeoMix-TFN | 25,017 | As for MolSets-SAGE, plus unsupported elements or a hexacoordinate anion without a 3D template ($[FAP]^-$, 65 rows) |
| DES | MolSets-SAGE | 605 | No salt |
| DES | GeoMix-TFN | 967 | No salt, or unsupported elements |
| CheW (each task) | MolSets-SAGE / GeoMix-TFN | 29,633 | No salt in any row |

### S2.3 Baseline input adaptations

Running every baseline on the same splits and formulations required small, model-specific changes to how inputs are supplied, without changes to the training procedure of each model. The adapters described in **main Section 4.7** normalize amounts within a formulation where required by the molecular-string and graph models. SMI-TED-IC writes amounts and temperature to four significant digits to remain within its tokenizer limit, and F-GCN uses CPU-backed TensorFlow input datasets to manage memory.

GeoMix-TFN conformers are generated using RDKit ETKDG[11] with seed 42 and MMFF[12] or UFF[13] optimization, placing disconnected ions 4 Å apart and using the implementation's fixed octahedral coordinates for $PF_6^-$ and $AsF_6^-$.

GeoMix-TFN and MolSets-SAGE map their standardized predictions back to the target scale before scoring; their salt input normally represents molality, with CALiSol retaining the published concentration and DES-common using molality up to 333 mol/kg. In ILThermo-common, however, the ionic liquid is frequently the majority component and molality reaches approximately $9.3 \times 10^5$ mol/kg, so both models receive salt mole fraction consistently across the five folds.

The XGBoost descriptors are specified in **main Section 4.7**, although only two vary in CheW because its compositions contain no salts or fluorine and share a single temperature.

# S3 Prediction Results and Ablations

The study comprises 305 fits in total: 150 on the five full benchmarks, 80 on the two common subsets, 30 component ablations, 35 mechanism ablations, five direct-IC fits and five composition-disjoint fits.

## S3.1 Five-fold evaluation on CALiSol

The per-fold diagnostics in **Supplementary Sections S3.1.1 and S3.1.2** follow the CALiSol split assignments in **Supplementary Table S4** and the validation protocol in **main Section 4.6**, with **Supplementary Figure S1** comparing the prediction distributions for log-transformed and direct conductivity targets. The displayed points are from fold 1, while the annotations summarize the five fitted models.

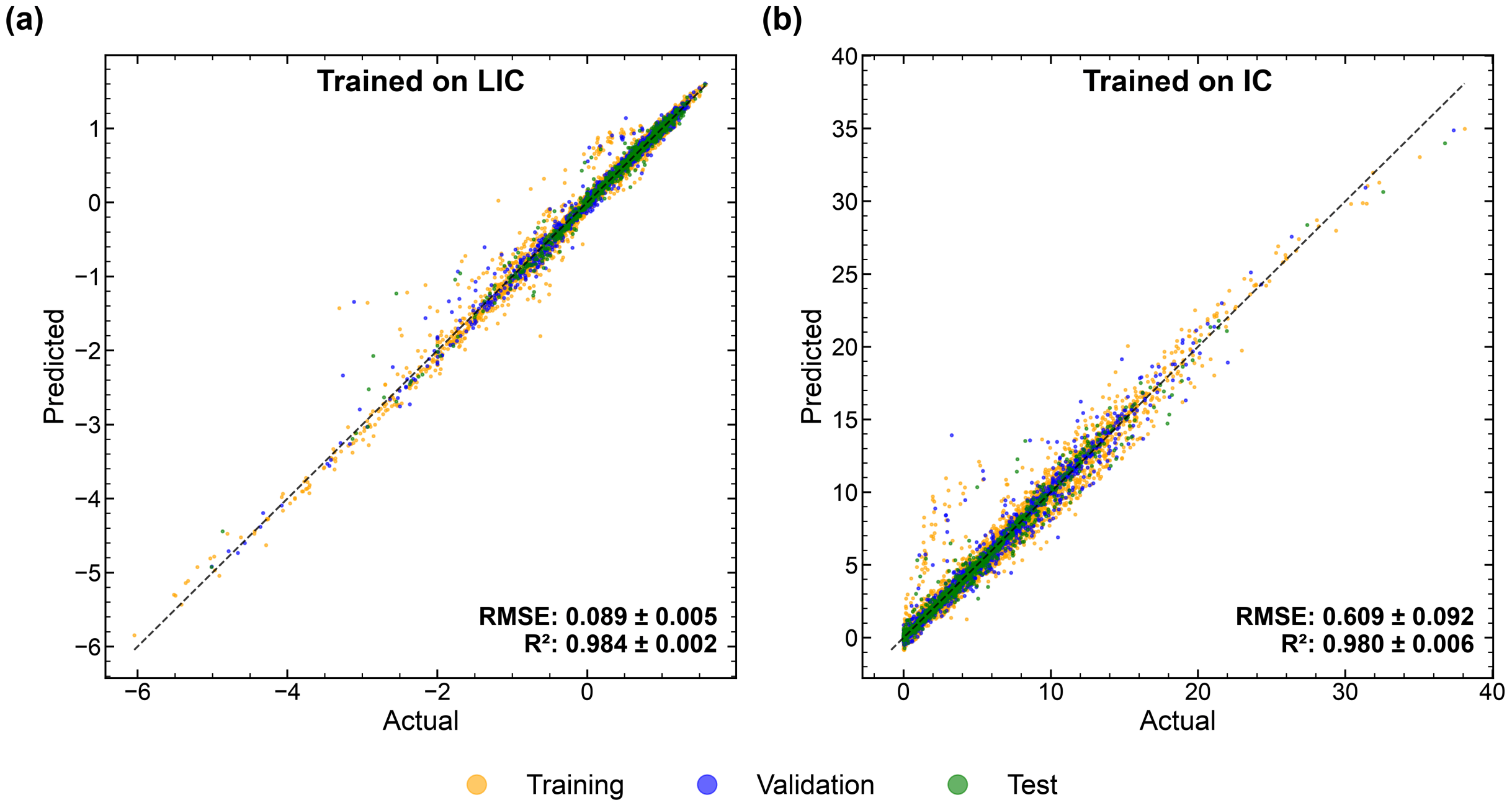


**Supplementary Figure S1: CALiSol predictions with log-transformed and direct conductivity targets.** Panel (a) uses LIC on the $\log_{10}(\mathrm{mS/cm})$ scale and panel (b) uses IC in mS/cm, showing training, validation and test points from fold 1 alongside annotations that summarize the five test evaluations.

### S3.1.1 LIC model results

**Supplementary Table S6** gives the training, validation and test metrics for each LIC fit, whose aggregate test performance is reported in **main Table 1**, and **Supplementary Figure S2** shows the corresponding predictions and loss histories.

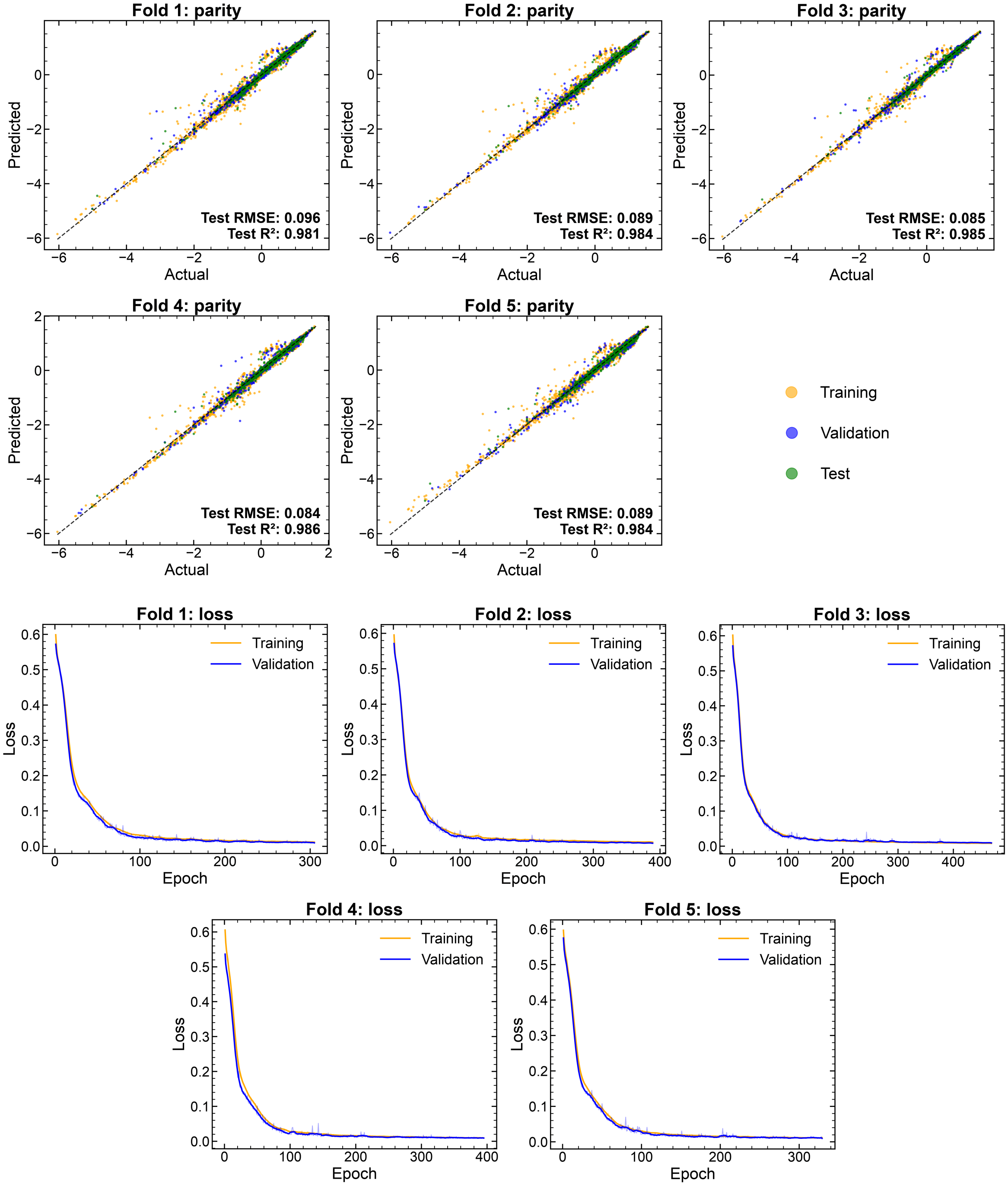


**Supplementary Figure S2: Parity plots and loss histories for the five CALiSol LIC fits.** The top two rows show training, validation and shared-test predictions for folds 1–5 on the $\log_{10}(\mathrm{mS/cm})$ scale, each with that fold's test metrics. The bottom two rows show the corresponding training and validation loss versus epoch, with different history lengths arising from early stopping.

**Supplementary Table S6: CALiSol LIC results by fold.** Training and validation metrics correspond to the selected checkpoint in each fold, with every fold evaluated on the same held-out test observations. RMSE uses the LIC scale defined in **Supplementary Table S3**, whereas $R^2$ is dimensionless.

| Fold | Train RMSE | Train $R^2$ | Val. RMSE | Val. $R^2$ | Test RMSE | Test $R^2$ |
|---|---|---|---|---|---|---|
| 1 | 0.092 | 0.986 | 0.094 | 0.985 | 0.096 | 0.981 |
| 2 | 0.086 | 0.988 | 0.083 | 0.989 | 0.089 | 0.984 |
| 3 | 0.076 | 0.990 | 0.095 | 0.985 | 0.085 | 0.985 |
| 4 | 0.080 | 0.989 | 0.090 | 0.985 | 0.084 | 0.986 |
| 5 | 0.086 | 0.987 | 0.096 | 0.985 | 0.089 | 0.984 |

### S3.1.2 IC model results

**Supplementary Table S7** and **Supplementary Figure S3** provide the per-fold metrics, predictions and loss histories for the direct-IC fits, whose aggregate test RMSE of $0.609 \pm 0.092$ mS/cm and $R^2$ of $0.980 \pm 0.006$ are compared with the LIC model in **main Table 1**.

**Supplementary Table S7: CALiSol direct-IC results by fold.** RMSE is reported in mS/cm, and $R^2$ is dimensionless. The five fits use the same split assignments as the LIC study and are evaluated on the same held-out observations.

| Fold | Train RMSE | Train $R^2$ | Val. RMSE | Val. $R^2$ | Test RMSE | Test $R^2$ |
|---|---|---|---|---|---|---|
| 1 | 0.656 | 0.977 | 0.728 | 0.973 | 0.627 | 0.980 |
| 2 | 0.508 | 0.987 | 0.478 | 0.988 | 0.488 | 0.988 |
| 3 | 0.697 | 0.975 | 0.798 | 0.964 | 0.725 | 0.973 |
| 4 | 0.635 | 0.979 | 0.700 | 0.975 | 0.655 | 0.978 |
| 5 | 0.531 | 0.985 | 0.567 | 0.983 | 0.548 | 0.984 |

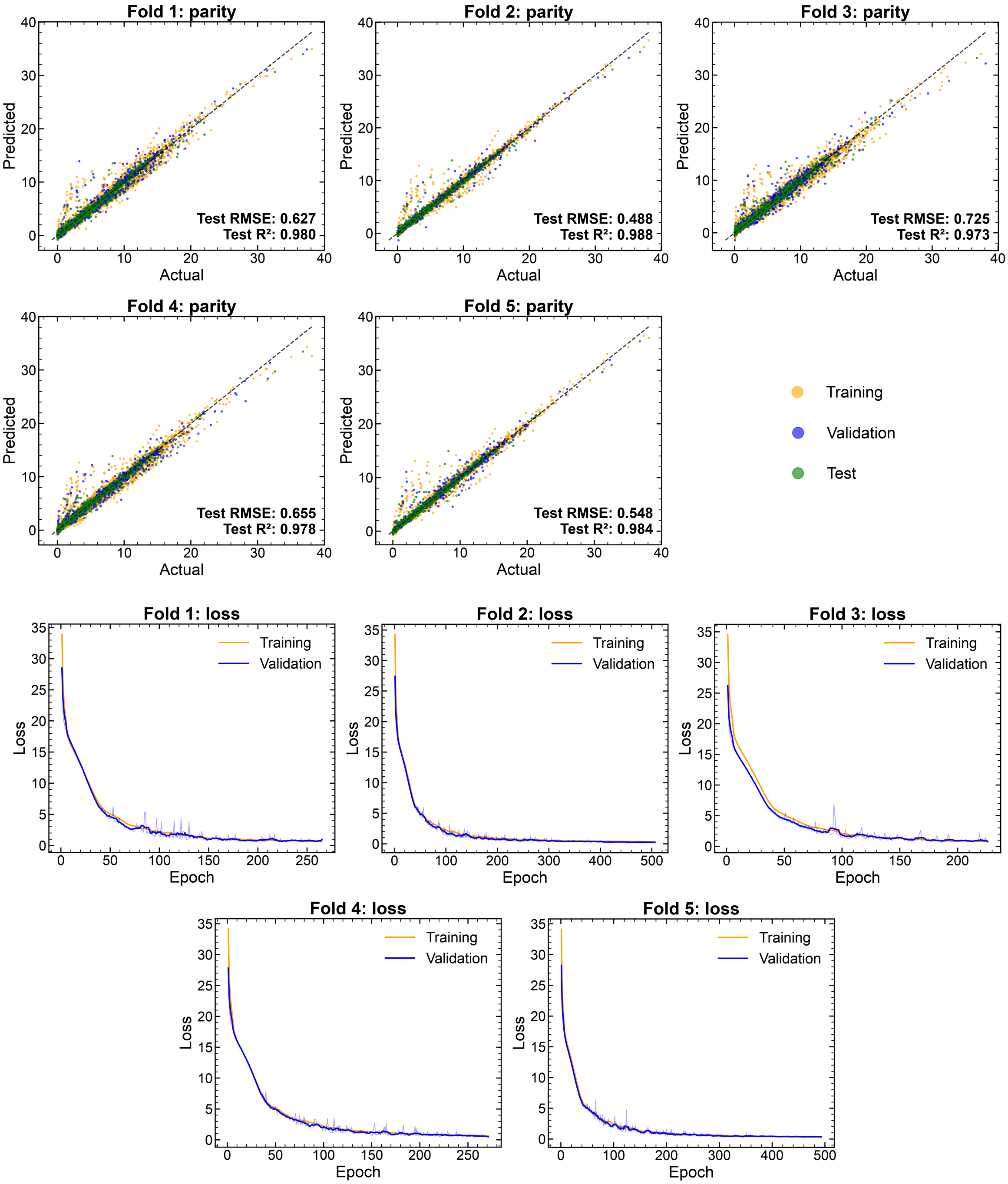


**Supplementary Figure S3: Parity plots and loss histories for the five CALiSol direct-IC fits.** The top two rows show training, validation and shared-test predictions for folds 1–5 in mS/cm together with fold-specific test metrics, while the bottom two rows show the corresponding training and validation loss versus epoch. Colors and panel layout match **Supplementary Figure S2**.

### S3.2 Full benchmarks and common-subset comparisons

**Supplementary Figures S4–S10** compare the prediction distributions of all trained models on each dataset, showing points from fold 1 alongside annotations that summarize the five test evaluations. These plots show how residuals vary across the target range and between training, validation and test observations; **main Table 2** gives the aggregate metrics.

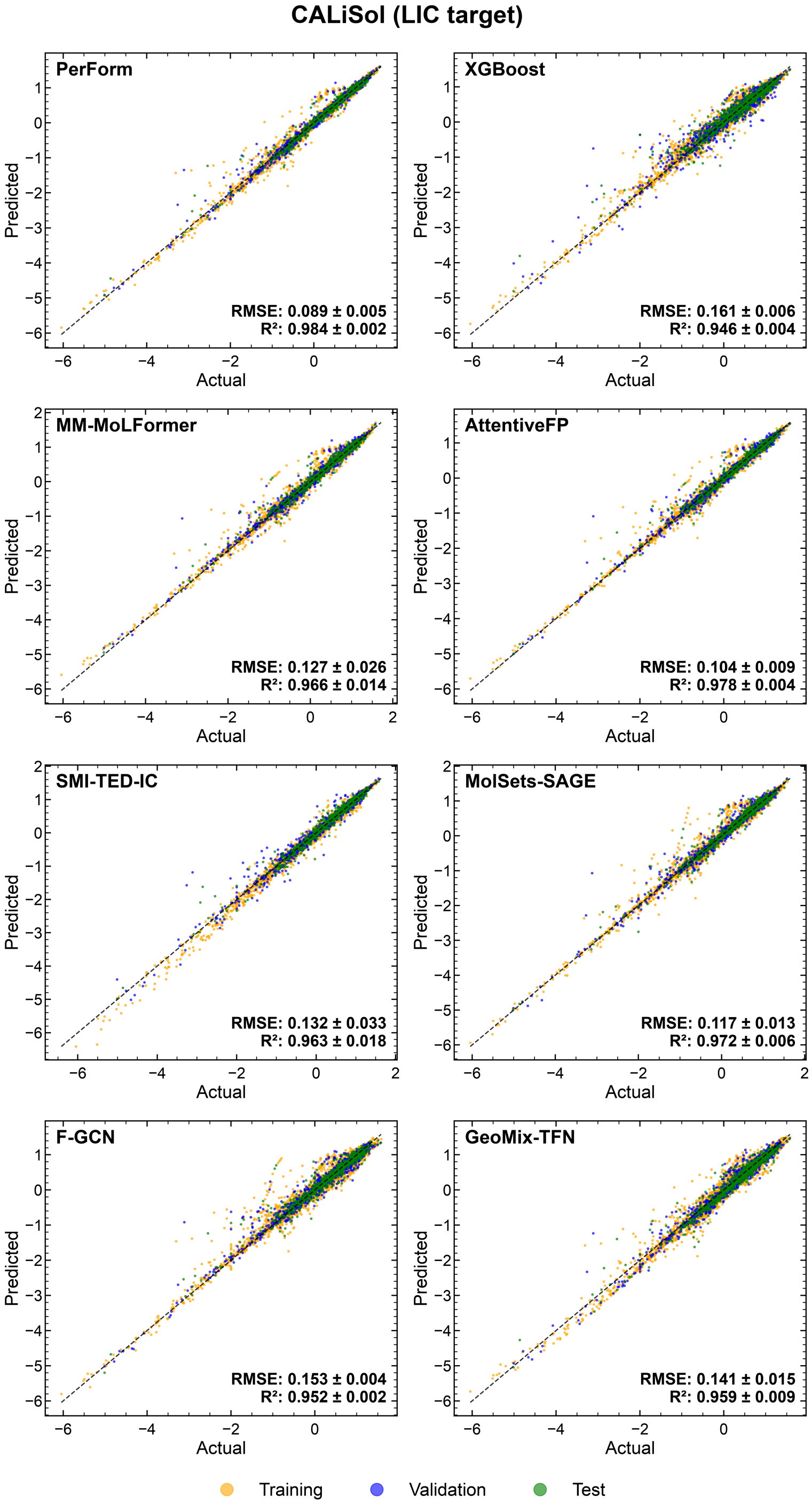


**Supplementary Figure S4: Baseline comparison on CALiSol.** Training (orange), validation (blue) and test (green) points show fold-1 predictions, while annotations report test mean $\pm$ sample standard deviation across the five fitted models. Axes and RMSE use $\log_{10}(\mathrm{mS/cm})$, $R^2$ is dimensionless, and the dashed line shows where predictions match the dataset values. All eight models use the same supported formulations.

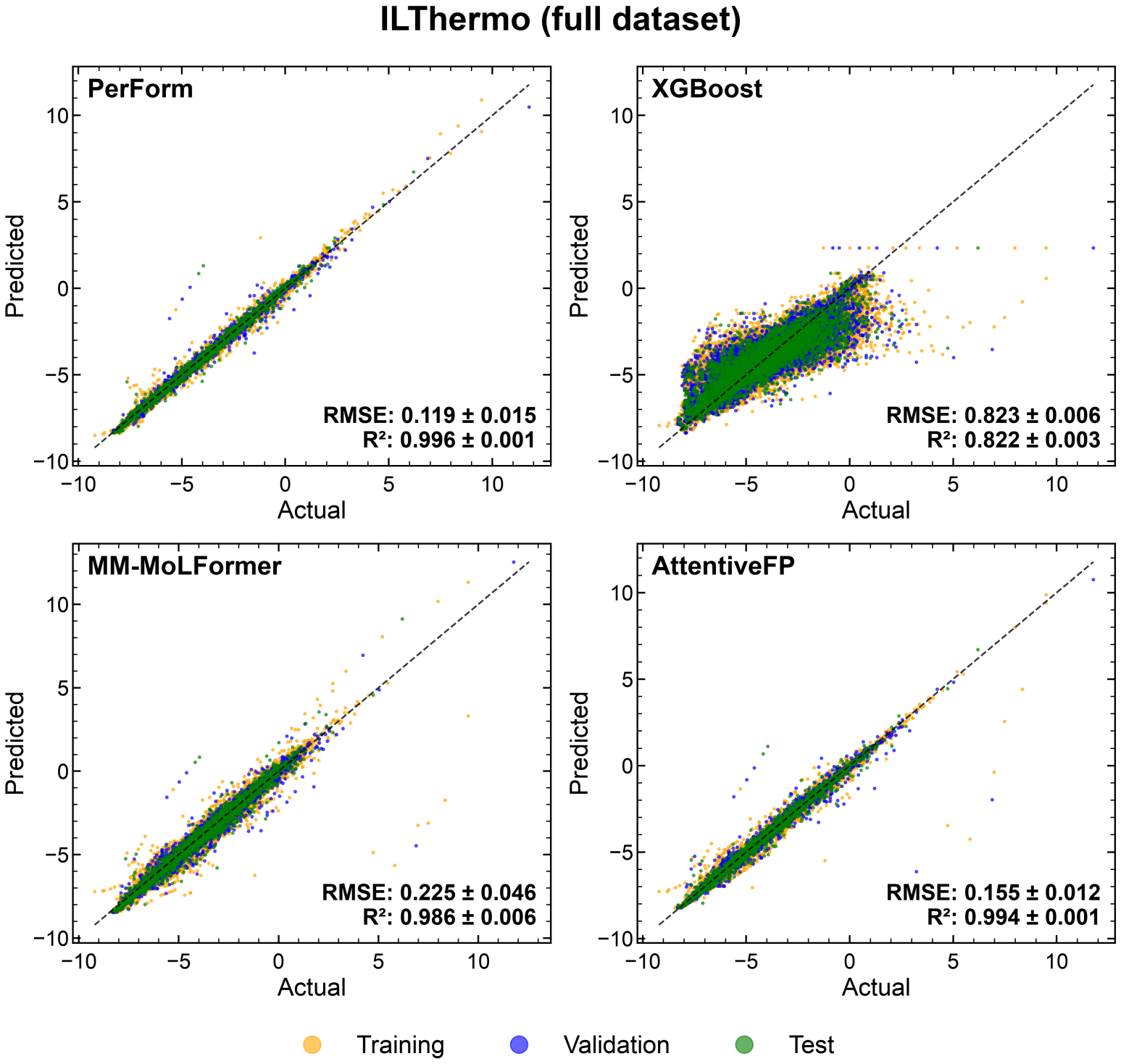


**Supplementary Figure S5: Baseline comparison on ILThermo.** Training (orange), validation (blue) and test (green) points show fold-1 predictions, while annotations report test mean $\pm$ sample standard deviation across the five fitted models. Axes and RMSE use $\ln(\mathrm{Pa\,s})$, $R^2$ is dimensionless, and the dashed line shows where predictions match the dataset values. The comparison includes every implementation supporting all rows of the full dataset.

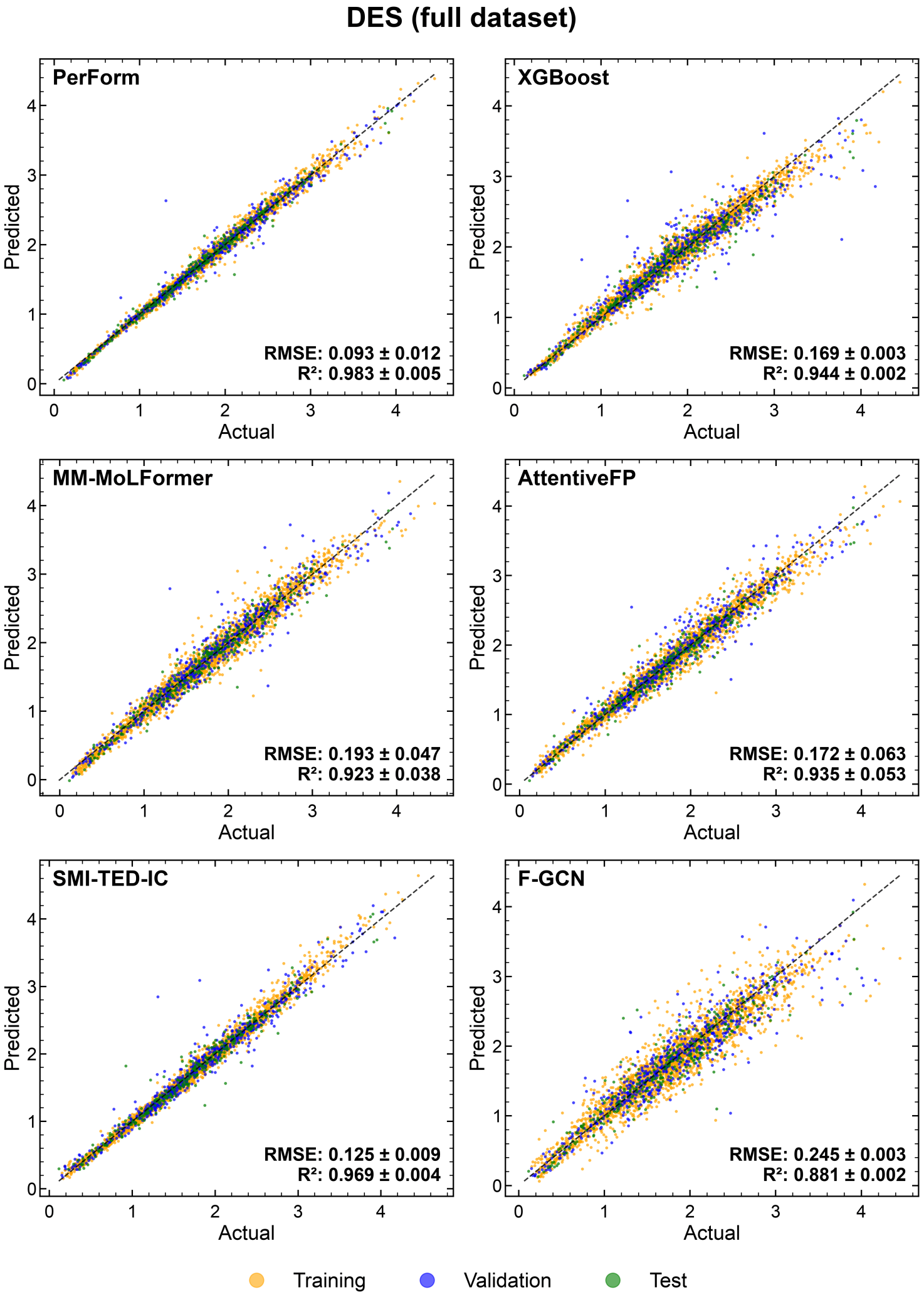


**Supplementary Figure S6: Baseline comparison on DES.** Training (orange), validation (blue) and test (green) points show fold-1 predictions, while annotations report test mean ± sample standard deviation across the five fitted models. Axes and RMSE use $\log_{10}(\mathrm{mPa\,s})$, $R^2$ is dimensionless, and the dashed line shows where predictions match the dataset values. The comparison includes every implementation supporting all rows of the full dataset.

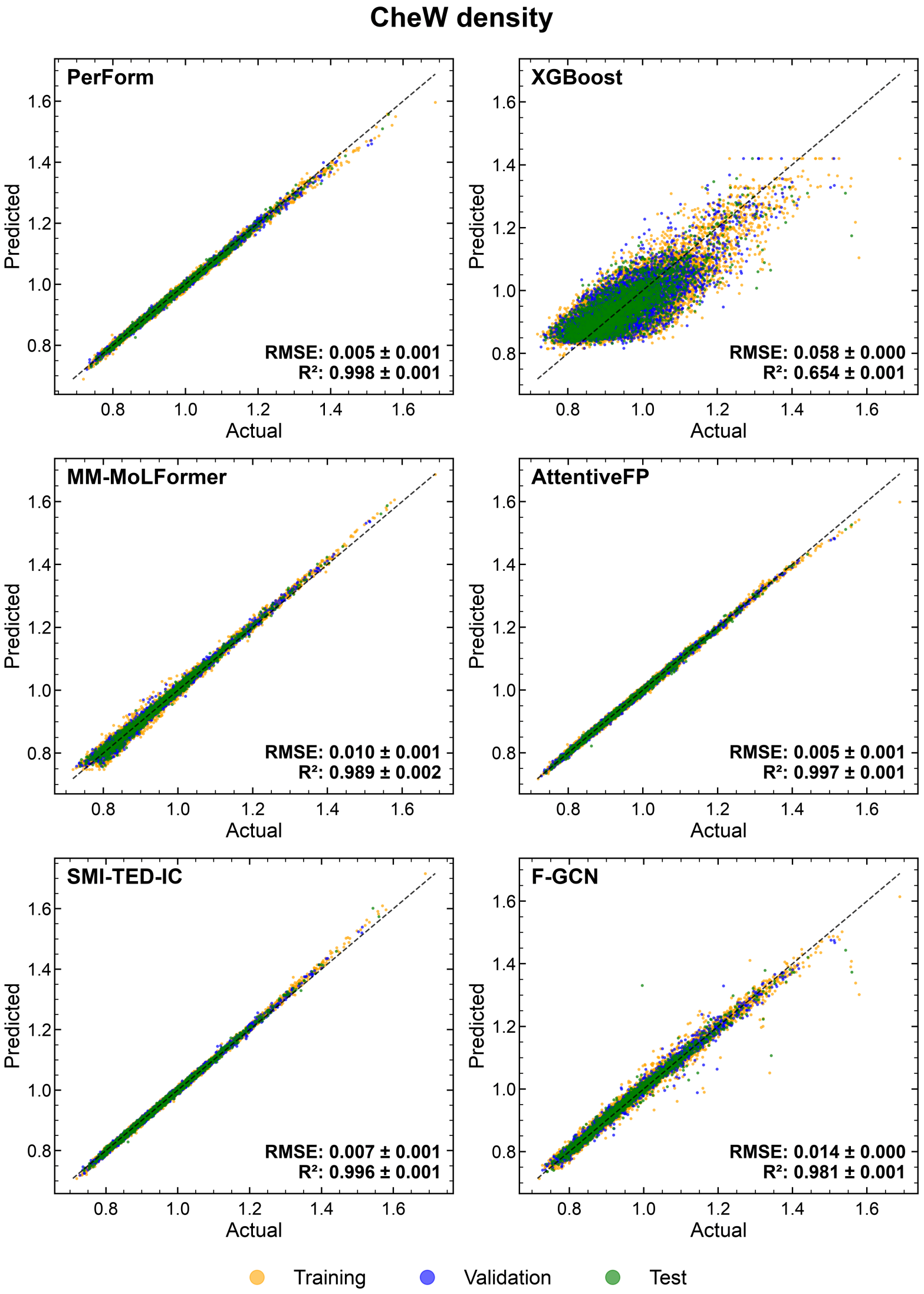


**Supplementary Figure S7: Baseline comparison on CheW density.** Training (orange), validation (blue) and test (green) points show fold-1 predictions, while annotations report test mean $\pm$ sample standard deviation across the five fitted models. Axes and RMSE use $g/cm^3$, $R^2$ is dimensionless, and the dashed line shows where predictions match the dataset values. The comparison includes every implementation supporting all rows of the full dataset.

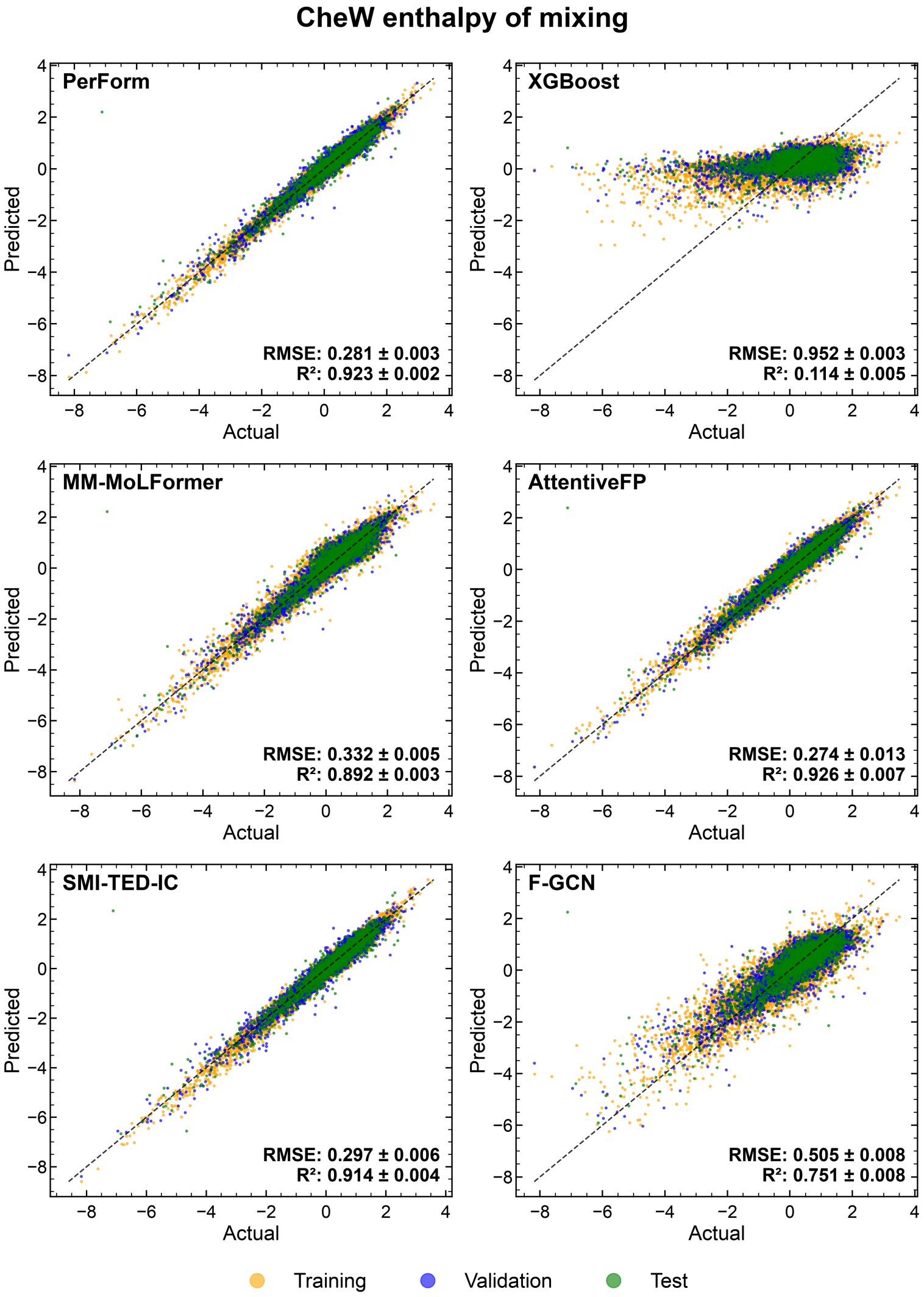


**Supplementary Figure S8: Baseline comparison on CheW enthalpy.** Training (orange), validation (blue) and test (green) points show fold-1 predictions, while annotations report test mean ± sample standard deviation across the five fitted models. Axes and RMSE use kJ/mol, $R^2$ is dimensionless, and the dashed line shows where predictions match the dataset values. The comparison includes every implementation supporting all rows of the full dataset.

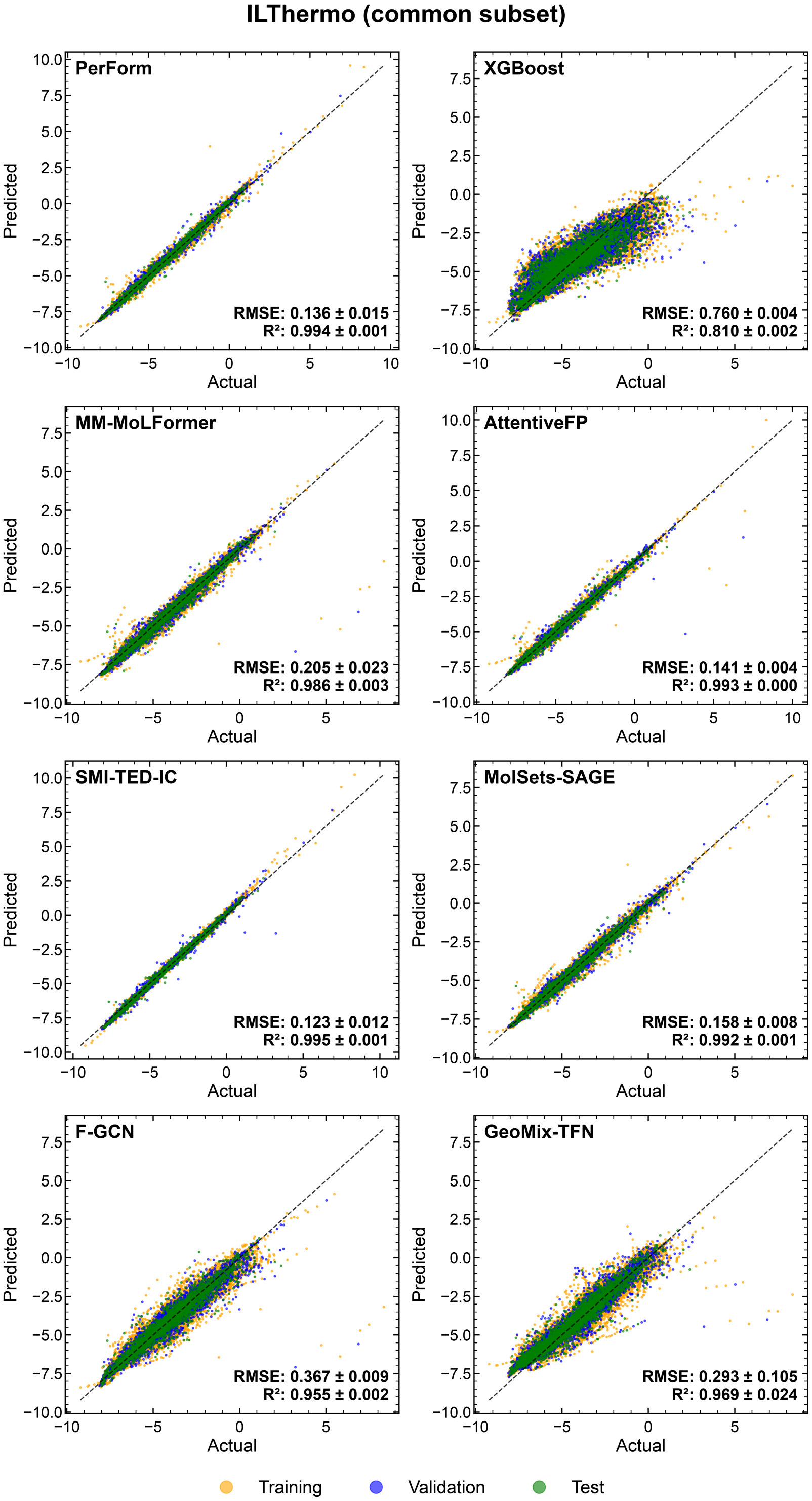


**Supplementary Figure S9: Baseline comparison on ILThermo-common.** Training (orange), validation (blue) and test (green) points show fold-1 predictions, while annotations report test mean ± sample standard deviation across the five fitted models. Axes and RMSE use $\ln(\mathrm{Pa\,s})$, $R^2$ is dimensionless, and the dashed line shows where predictions match the dataset values. All eight models use the same supported formulations.

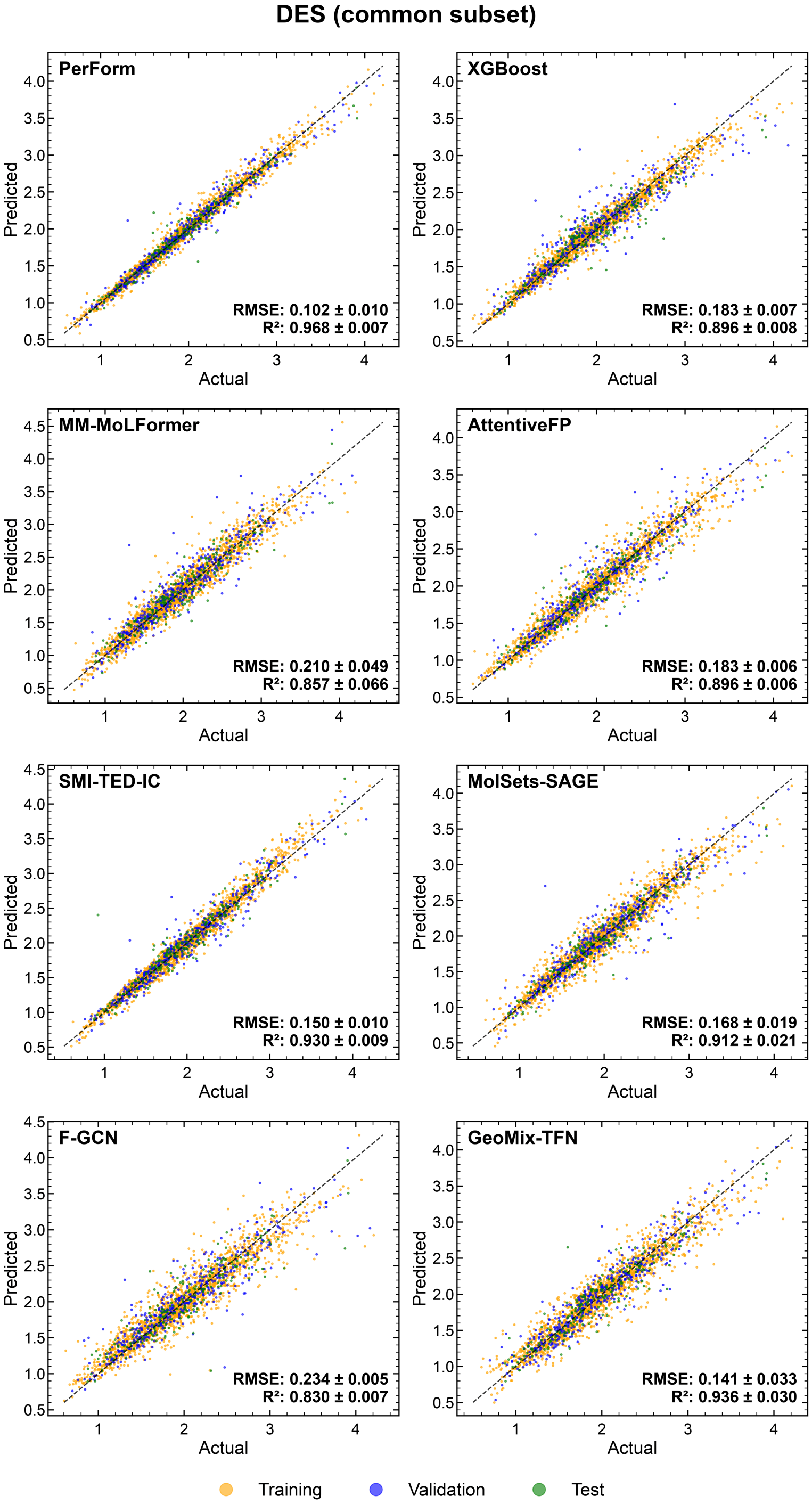


**Supplementary Figure S10: Baseline comparison on DES-common.** Training (orange), validation (blue) and test (green) points show fold-1 predictions, while annotations report test mean $\pm$ sample standard deviation across the five fitted models. Axes and RMSE use $\log_{10}(\mathrm{mPa\,s})$, $R^2$ is dimensionless, and the dashed line shows where predictions match the dataset values. All eight models use the same supported formulations.

### S3.3 Composition overlap and generalization to unseen compositions

Since a random row split can test temperature interpolation for a previously represented composition, **Supplementary Table S8** reports results separately for the unseen-composition subset defined in **main Section 4.6**, with counts varying across folds because the training rows differ even though the full test set is fixed. The two CheW tasks have one row per composition and hence no train–test composition overlap, so their full-test results in **main Table 2** already evaluate unseen compositions.

**Supplementary Table S8: Performance on test compositions absent from the corresponding training fold.** Counts give the range of unseen test observations across five folds, with RMSE and $R^2$ reported as mean ± sample standard deviation. RMSE uses the target scale in **Supplementary Table S3** and $R^2$ is dimensionless; the models are evaluated on subsets of the original row-level test sets without retraining on composition-disjoint splits.

| Dataset | Unseen test rows | RMSE | $R^2$ |
| --- | --- | --- | --- |
| CALiSol | 344–354 | 0.094±0.004 | 0.963±0.003 |
| ILThermo | 482–492 | 0.128±0.009 | 0.995±0.001 |
| DES | 9–11 | 0.234±0.060 | 0.901±0.051 |
| ILThermo-common | 334–344 | 0.166±0.015 | 0.991±0.002 |
| DES-common | 6–8 | 0.379±0.077 | 0.740±0.100 |

In the strict CALiSol leave-mixture-out experiment of **main Section 2.3**, PerForm reaches RMSE $0.130 \pm 0.029$ on the LIC scale and $R^2 = 0.970 \pm 0.015$ on its 1,059 test observations. Approximately 92–94% of test rows share their component set with a training composition at different amounts, so this experiment evaluates new compositions within largely represented systems.

Separately from the composition analyses, **Supplementary Table S9** evaluates multi-salt prediction through the salt-count partition of the full ILThermo test set. These results come from fits to full ILThermo, including the multi-salt rows excluded from the common subset, with 21 test observations in the three-salt group.

**Supplementary Table S9: PerForm test performance by salt count on full ILThermo.** Values are mean ± sample standard deviation over five fitted models evaluated on the same test observations within each salt-count group, with RMSE on the ILThermo scale defined in **Supplementary Table S3** and dimensionless $R^2$.

| Salts per row | Test rows | RMSE | $R^2$ |
| --- | --- | --- | --- |
| 0 | 251 | 0.099±0.009 | 0.990±0.002 |
| 1 | 5,531 | 0.126±0.017 | 0.995±0.001 |
| 2 | 1,196 | 0.085±0.012 | 0.998±0.000 |
| 3 | 21 | 0.069±0.044 | 0.993±0.007 |

### S3.4 Within-temperature-bin performance

**Supplementary Table S10** reports CALiSol LIC test performance within fixed temperature intervals, scoring the same test observations in every fold. These results evaluate prediction across the observed compositions within each temperature interval; **main Figure 3** shows the temperature dependence and **main Table 3** the temperature ablation.

**Supplementary Table S10: CALiSol LIC performance within temperature bins.** Values are mean ± sample standard deviation over five test evaluations, with RMSE on the LIC scale defined in **Supplementary Table S3** and dimensionless $R^2$. The final bin contains only one observation, so its $R^2$ is undefined.

| Temperature interval ($^\circ$C) | Test rows | RMSE | $R^2$ |
| --- | --- | --- | --- |
| $(-\infty, -50]$ | 36 | 0.105±0.028 | 0.991±0.005 |
| $(-50, -10]$ | 310 | 0.093±0.004 | 0.972±0.002 |
| $(-10, 10]$ | 198 | 0.061±0.011 | 0.976±0.009 |
| $(10, 25]$ | 106 | 0.103±0.006 | 0.955±0.005 |
| $(25, 30]$ | 75 | 0.041±0.007 | 0.955±0.016 |
| $(30, 50]$ | 183 | 0.063±0.004 | 0.945±0.007 |
| $(50, 80]$ | 103 | 0.057±0.004 | 0.966±0.005 |
| $(80, 200]$ | 16 | 0.341±0.048 | 0.893±0.030 |
| $(200, \infty)$ | 1 | 0.121±0.044 | – |

### S3.5 Detailed component ablation results

The component ablations in **main Table 3** remove modules or input pathways from the full model. “No MOTIF” replaces the molecular encoder with a token embedding, while “No formulation attention” removes the inter-component attention block, and “No molar ratio” and “No temperature” remove their respective input pathways. The minimal model retains the MOTIF encoder, pooling and prediction head but omits the amount, temperature and formulation-attention pathways; “Softmax (no ReLU)” instead removes ReLU from the global MOTIF attention branch. **Supplementary Figures S11 and S12** show the corresponding prediction distributions and loss histories.

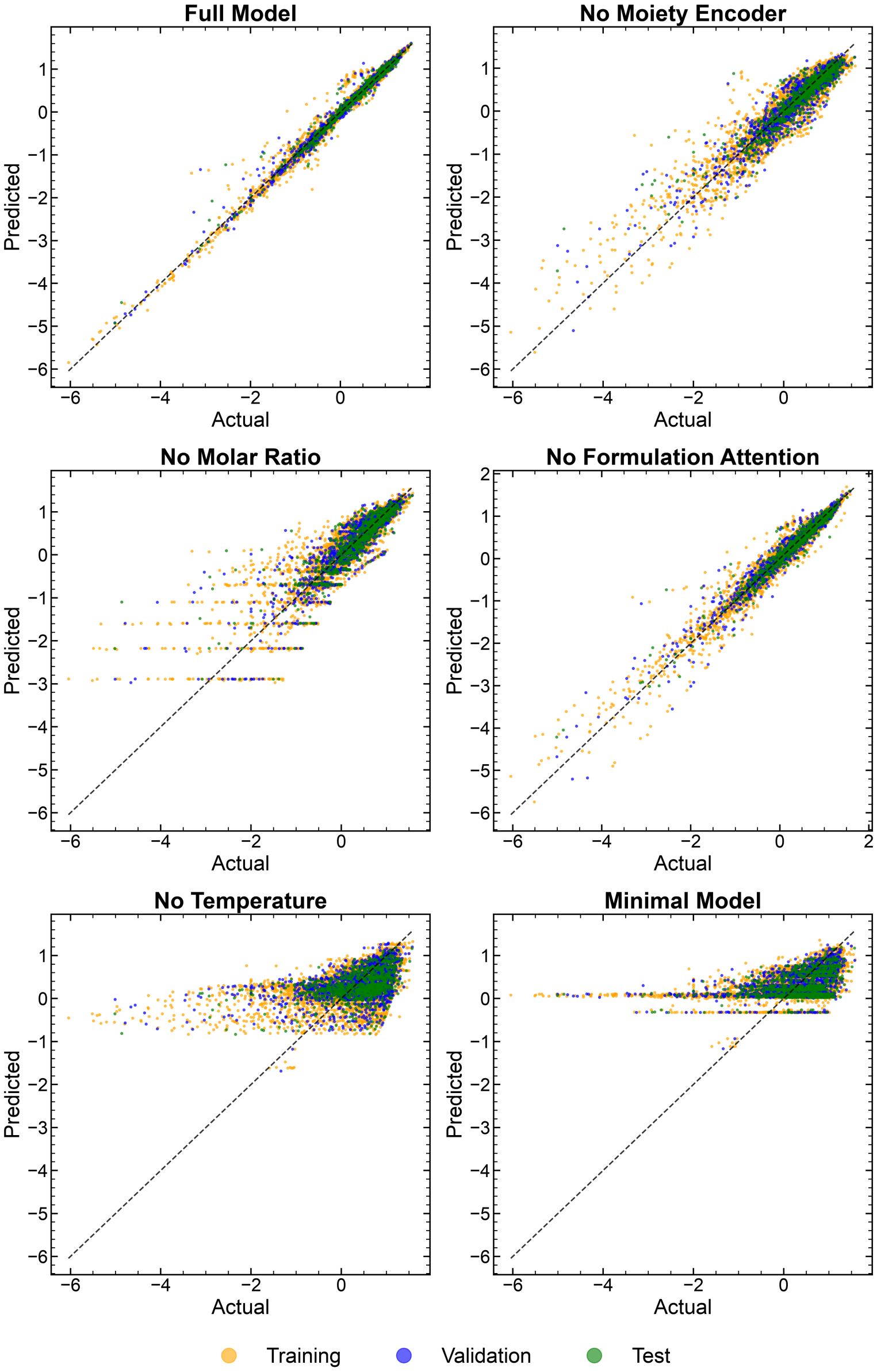


**Supplementary Figure S11: CALiSol predictions for the displayed component ablations.** The six panels show full PerForm, no moiety encoder (No MOTIF), no molar ratio, no formulation attention, no temperature and the minimal model. Training, validation and test predictions are shown for fold 1 on the $\log_{10}(\mathrm{mS/cm})$ scale. Aggregate RMSE and $R^2$ are given in **main Table 3**.

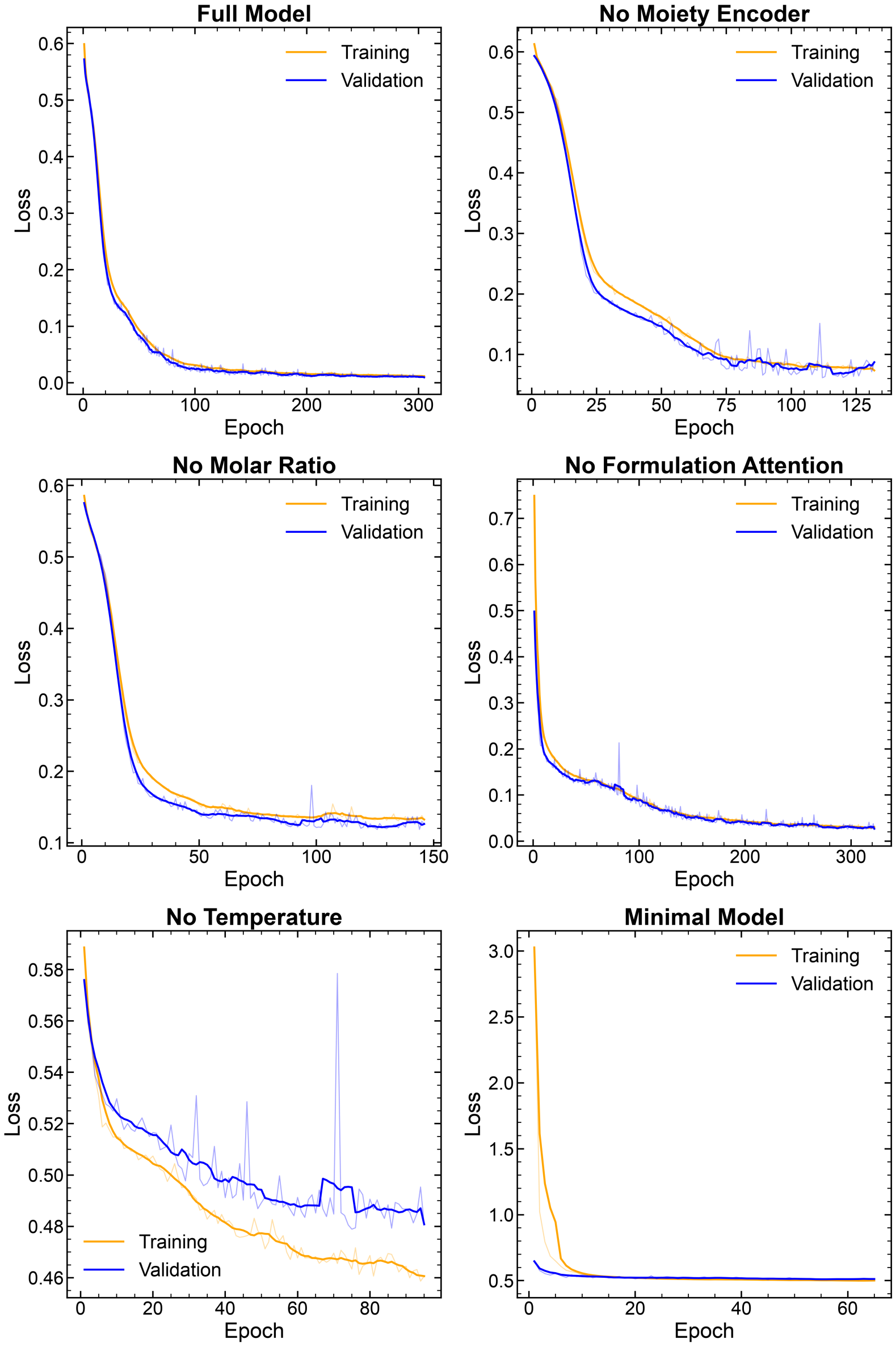


**Supplementary Figure S12: CALiSol training and validation loss histories for the displayed component ablations.** Panels correspond to the same fold and configurations as **Supplementary Figure S11**. Axes show loss against epoch; scales and stopping epochs differ between panels. Removing temperature or retaining only the minimal model leaves substantially larger losses than full PerForm.

### S3.6 Mechanism ablations

The mechanism ablations retain the available inputs while changing one design choice, distinguishing the benefit of a particular operation from that of the information it receives. Within MOTIF, vanilla attention removes the adjacency and distance priors, Hadamard adjacency replaces the hard adjacency mask, and additive distance bias replaces multiplicative distance weighting. At the formulation level, a role-assigned encoder adds solvent/salt role embeddings, temperature and molar-ratio concatenation replace the corresponding learned gates, and the Deep Sets alternative[3] replaces formulation attention with a permutation-invariant aggregator. RMSE and $R^2$ for all variants are reported in **main Table 3**.

## S4 Experimental Validation and Interpretability

### S4.1 Unseen-formulation validation

To test PerForm on formulations outside its training data, the five CALiSol models were applied to twelve published electrolytes that we prepared and measured in-house, as described in **main Sections 2.5 and 4.9**. **Main Table 4** compares the mean prediction with our measurements, and **Supplementary Table S11** gives the prediction of each individual model, showing how closely the five fitted models agree on each formulation.

**Supplementary Table S11: Predictions of the five CALiSol models for the twelve electrolytes measured in-house.** Each fold column reports, at 25 °C, the prediction of the model fitted on that cross-validation fold, and the mean ± sample standard deviation across the five models is the value reported in **main Table 4**. All conductivities are in mS/cm.

| | **PerForm Prediction by Fold** | | | | | | |
|---|---|---|---|---|---|---|---|
| **Electrolyte Formulation** | **1** | **2** | **3** | **4** | **5** | **Mean ± SD** | **Measured** |
| *Carbonate-Based Electrolytes* | | | | | | | |
| 7.836 PC : 1.693 DEC : 1.495 $LiBF_4$ [14] | 2.65 | 2.53 | 2.27 | 3.19 | 3.05 | 2.74 ± 0.38 | 2.40 |
| 9.795 PC : 1.504 $LiBF_4$ [14] | 1.99 | 2.47 | 2.33 | 2.38 | 2.40 | 2.32 ± 0.19 | 1.90 |
| 1.0 M $LiBF_4$ in PC [15] | 2.92 | 3.13 | 3.30 | 3.48 | 3.58 | 3.28 ± 0.27 | 3.10 |
| 1 M $LiPF_6$ in PC [16] | 6.76 | 6.03 | 6.47 | 5.94 | 6.65 | 6.37 ± 0.37 | 5.61 |
| 1 M LiFSI in EMC:DMC:DEC:TTE:BTFE [17] | 2.44 | 0.54 | 0.52 | 0.36 | 1.11 | 1.00 ± 0.86 | 1.58 |
| *Ether-Based Electrolytes* | | | | | | | |
| 0.9 M LiFSI in THF [18] | 13.65 | 14.18 | 11.49 | 14.50 | 8.30 | 12.42 ± 2.58 | 12.50 |
| 1 M LiFSI in MPE [19] | 2.62 | 4.49 | 3.88 | 5.56 | 3.46 | 4.00 ± 1.11 | 6.72 |
| 3 M LiFSI in DEE [20] | 1.70 | 2.51 | 2.39 | 2.35 | 2.09 | 2.21 ± 0.32 | 8.23 |
| 1.2 M LiFSI in F6DEE [21] | 2.30 | 0.33 | 0.77 | 1.02 | 0.82 | 1.05 ± 0.74 | 4.72 |
| 0.9 M LiFSI in DMM [20] | 3.98 | 6.33 | 4.38 | 2.62 | 2.96 | 4.05 ± 1.46 | 3.01 |
| 1 M LiFSI in FDMB [22] | 5.10 | 5.90 | 2.17 | 5.44 | 6.00 | 4.92 ± 1.58 | 3.61 |
| 1 M LiTFSI in DME [22] | 6.99 | 4.11 | 6.18 | 3.41 | 5.05 | 5.15 ± 1.46 | 16.10 |

### S4.2 Model interpretability: attention visualization

Attention maps indicate which moiety pairs the trained MOTIF encoder weights most strongly when it builds a molecular representation. **Supplementary Figure S13** shows the moiety-level attention for tetraethyl orthosilicate (TEOS), 2-[2-(2,2-difluoroethoxy)ethoxy]-1,1,1-trifluoroethane (F5DEE) and lithium bis(trifluoromethanesulfonyl)imide (LiTFSI) discussed in **main Section 2.6**, extracted as described in **main Section 4.8** (*Attention analysis*).

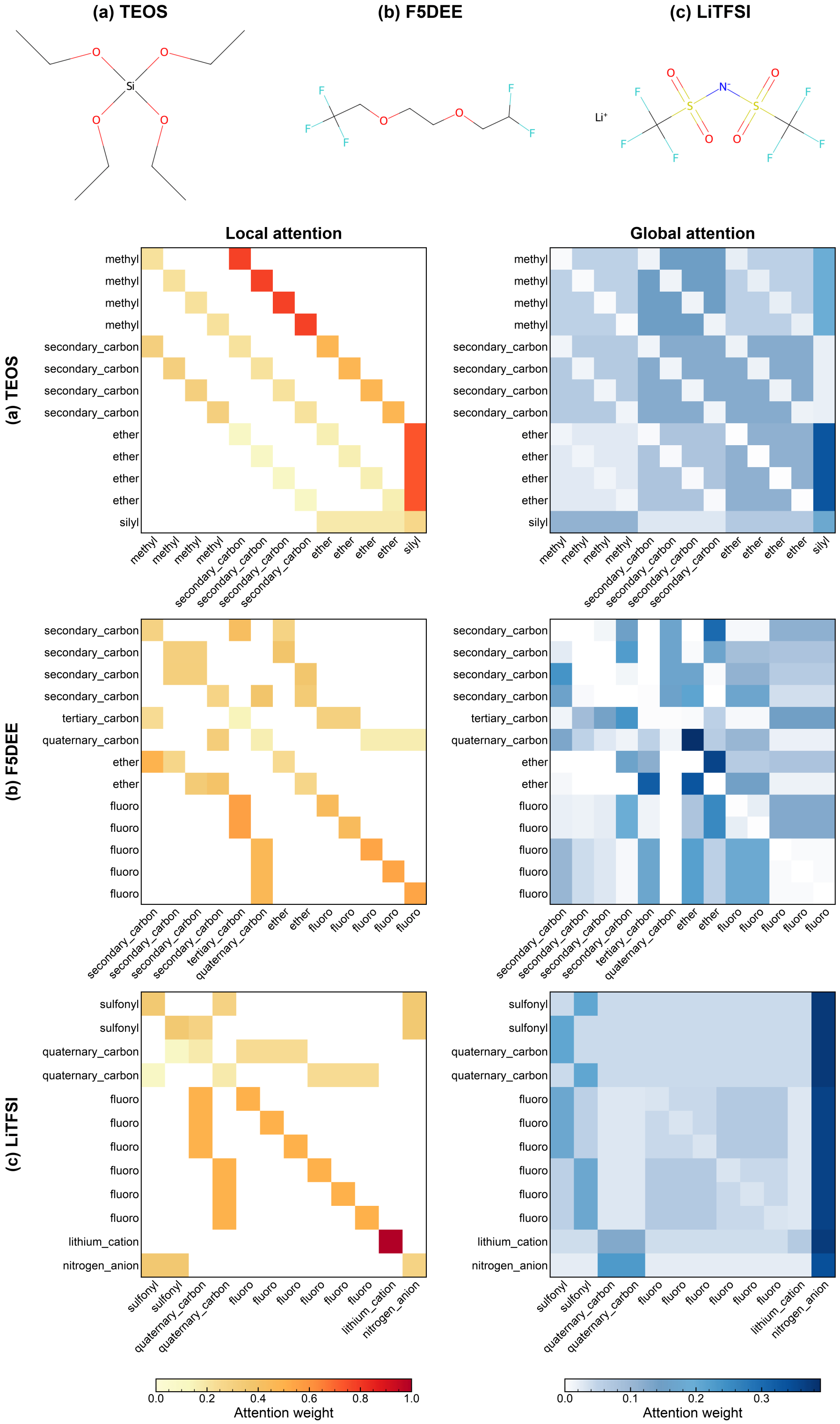


**Supplementary Figure S13: Moiety-level attention for three selected electrolyte components.** Molecular structures appear above the heatmaps for (a) TEOS, (b) F5DEE and (c) LiTFSI, with local attention on the left and global attention on the right. Weights from the final MOTIF layer are averaged over six heads and shown on separate color scales for the two attention types.

# S5 Model Configuration and Computational Performance

## S5.1 Configuration record

The architecture, optimization, data-augmentation and cross-validation settings of PerForm, summarized in **main Section 4.5** (*Training and computational implementation*), are recorded in **Supplementary Table S12**.

**Supplementary Table S12: PerForm hyperparameters for architecture and training.** Architecture, optimization, data augmentation and cross-validation settings are shown.

| **Hyperparameter** | **Value** |
| --- | --- |
| *Model Architecture* | |
| Model dimension ($d_{model}$) | 516 |
| MOTIF layers | 4 |
| MOTIF attention heads | 6 |
| Formulation attention heads | 6 |
| MOTIF dropout | 0.1 |
| Formulation attention dropout | 0.1 |
| Prediction head dropout | 0.1 |
| *Training Configuration* | |
| Batch size | 64 |
| Maximum training epochs | 600 |
| Early-stopping patience | 40 epochs |
| Optimizer | AdamW |
| Weight decay | 0.01 |
| Max learning rate | $7 \times 10^{-5}$ |
| LR scheduler | OneCycleLR |
| Warmup percentage | 20% |
| Base momentum | 0.85 |
| Max momentum | 0.95 |
| LR division factor | 25.0 |
| Final LR division factor | 100.0 |
| *Data Augmentation* | |
| Molar ratio noise range | ±0.03 (±3%) |
| *Cross-Validation* | |
| Random seed | 42 |
| Fitted folds | 5 |
| Shared test set size | 10% |

## S5.2 Computational requirements and runtime

**Supplementary Table S13** reports PerForm's training time, completed epochs and peak GPU memory for the five full benchmarks, with training time covering model fitting and peak memory denoting the maximum allocated during training. The timings exclude feature processing and evaluation and reflect runs completed with early stopping rather than a fixed 600-epoch training budget.

**Supplementary Table S13: PerForm training cost on the full benchmarks.** Training time is mean ± sample standard deviation over five fits, while completed epochs and peak allocated memory give the fold range, with GiB denoting $2^{30}$ bytes. Parameter counts differ slightly with the token vocabulary.

| Dataset | Training time (h) | Epochs | Peak GPU (GiB) | Parameters |
|---|---|---|---|---|
| CALiSol | 2.54±0.52 | 305–469 | 0.75–0.75 | 6,367,689 |
| ILThermo | 9.70±2.32 | 258–462 | 1.43–1.44 | 6,371,817 |
| DES | 0.74±0.20 | 267–463 | 0.61–0.61 | 6,369,753 |
| CheW density | 4.69±2.10 | 156–400 | 0.61–0.63 | 6,366,657 |
| CheW enthalpy | 2.49±0.20 | 189–229 | 0.61–0.63 | 6,366,657 |

## Supplementary References



\end{document}